\documentclass[10pt,twocolumn,letterpaper]{article}
\makeatletter
\def\input@path{{paper/}}
\makeatother
\usepackage[pagenumbers]{cvpr}
\usepackage[T1]{fontenc}
\usepackage{stfloats}
\usepackage{graphicx,tabularx,array}

\usepackage{enumitem}
\usepackage{multirow}
\usepackage{colortbl}
\usepackage{microtype}
\usepackage[hang,flushmargin]{footmisc}
\usepackage{booktabs}

\usepackage{amsfonts}
\usepackage{amsthm}
\usepackage{amssymb}
\usepackage{amsmath}

\usepackage[ruled,vlined]{algorithm2e}

\setlist[itemize]{align=parleft,left=0pt,topsep=1mm,itemsep=0mm,parsep=1mm}

\definecolor{azure(colorwheel)}{rgb}{0.0, 0.5, 1.0}
\definecolor{nicegreen}{rgb}{0.0, 0.7, 0.1}
\definecolor{ashblue}{rgb}{0.36, 0.54, 0.66}
\definecolor{ashgrey}{rgb}{0.7, 0.75, 0.71}
\definecolor{applegreen}{rgb}{0.55, 0.71, 0.0}
\definecolor{blue}{rgb}{0.0, 0.0, 1.0}
\definecolor{postechred}{rgb}{0.784, 0.003, 0.313}
\definecolor{ballblue}{rgb}{0.13, 0.67, 0.8}
\definecolor{cornellred}{rgb}{0.7, 0.11, 0.11}
\definecolor{darkcyan}{rgb}{0.0, 0.55, 0.55}
\definecolor{CuGray}{gray}{0.9}
\definecolor{airforceblue}{rgb}{0.36, 0.54, 0.66}
\definecolor{pink}{cmyk}{0, 0.7808, 0.4429, 0.1412}
\definecolor{amethyst}{rgb}{0.6, 0.4, 0.8}
\definecolor{black}{rgb}{0.0, 0.0, 0.0}
\definecolor{tb3_yellow}{rgb}{0.996, 1.0, 0.6}
\definecolor{tb3_orange}{rgb}{0.980, 0.8, 0.604}
\definecolor{tb3_red}{rgb}{0.972, 0.6, 0.6}
\definecolor{dimgray}{rgb}{0.41, 0.41, 0.41}
\definecolor{brickred}{rgb}{0.8, 0.25, 0.33}
\definecolor{bleudefrance}{rgb}{0.19, 0.55, 0.91}
\definecolor{blue(ncs)}{rgb}{0.265, 0.445, 0.765}
\definecolor{blue(ryb)}{rgb}{0.01, 0.28, 1.0}
\definecolor{orange}{rgb}{1.0, 0.49, 0.0}
\definecolor{Gray}{gray}{0.88}
\definecolor{green(ncs)}{rgb}{0.0, 0.62, 0.42}
\definecolor{brightpink}{rgb}{1.0, 0.0, 0.5}
\definecolor{midgray}{rgb}{0.55, 0.55, 0.55}

\definecolor{kellygreen}{rgb}{0.3, 0.73, 0.09}
\newcolumntype{g}{>{\columncolor{CuGray}}c}
\newcolumntype{z}{>{\columncolor{CuGray}}l}

\renewcommand{\paragraph}[1]{\noindent\textbf{#1.}\,\,}

\usepackage{xspace}

\makeatletter
\def\@fnsymbol#1{\ensuremath{\ifcase#1\or *\or \dagger\or \ddagger\or
   \mathsection\or \mathparagraph\or \|\or **\or \dagger\dagger
   \or \ddagger\ddagger \else\@ctrerr\fi}}
\makeatother

\def\onedot{.\@\xspace}
 
\def\ie{\emph{i.e}\onedot}

\newcommand{\Fref}[1]{Fig.~\ref{#1}}
\newcommand{\Tref}[1]{Table~\ref{#1}}

\newcommand{\be}{\begin{eqnarray}}
\newcommand{\ee}{\end{eqnarray}}
\newcommand{\bee}{\begin{eqnarray*}}
\newcommand{\eee}{\end{eqnarray*}}

\newcommand{\matrixb}{\left[ \begin{array}}
\newcommand{\matrixe}{\end{array} \right]}

\newcommand{\para}[1]{\paragraph{#1}}

\usepackage{amssymb}
\usepackage{pifont}

\usepackage{tikz} %
\newcolumntype{Y}{>{\raggedright\arraybackslash}X}

\newcommand{\method}{RTGR\xspace}

\newif\ifincludesupplement
\includesupplementfalse

\definecolor{cvprblue}{rgb}{0.21,0.49,0.74}
\usepackage[pagebackref,breaklinks,colorlinks,allcolors=cvprblue]{hyperref}
\usepackage[capitalize]{cleveref}
\title{RTGR: Request, Teach, Ground, and Reuse for\\
Agentic Robot Skill Learning through Kinesthetic Teaching}
\author{Wonjun Jo\textsuperscript{1,3}\quad Yohan Park\textsuperscript{2}\quad Nam Hyeon-Woo\textsuperscript{4}\quad In So Kweon\textsuperscript{3}\quad Tae-Hyun Oh\textsuperscript{2}\\[3pt]
\normalsize \textsuperscript{1}POSTECH\qquad \textsuperscript{2}KAIST\qquad \textsuperscript{3}KIST\qquad \textsuperscript{4}Qualcomm}
\hypersetup{pdftitle={RTGR: Request, Teach, Ground, and Reuse for Agentic Robot Skill Learning through Kinesthetic Teaching},pdfauthor={Wonjun Jo, Yohan Park, Nam Hyeon-Woo, In So Kweon, Tae-Hyun Oh},pdfsubject={Preprint}}
\def\ProjectURL{https://rtgr-robot.github.io/}
\newcommand{\ProjectPage}{\href{\ProjectURL}{\mbox{Project page}}}

\begin{document}
\twocolumn[{
\renewcommand{\twocolumn}[1][]{#1}
\maketitle
\noindent
\begin{minipage}{\textwidth}
\vspace{-5mm}
\centering
\includegraphics[width=\linewidth]{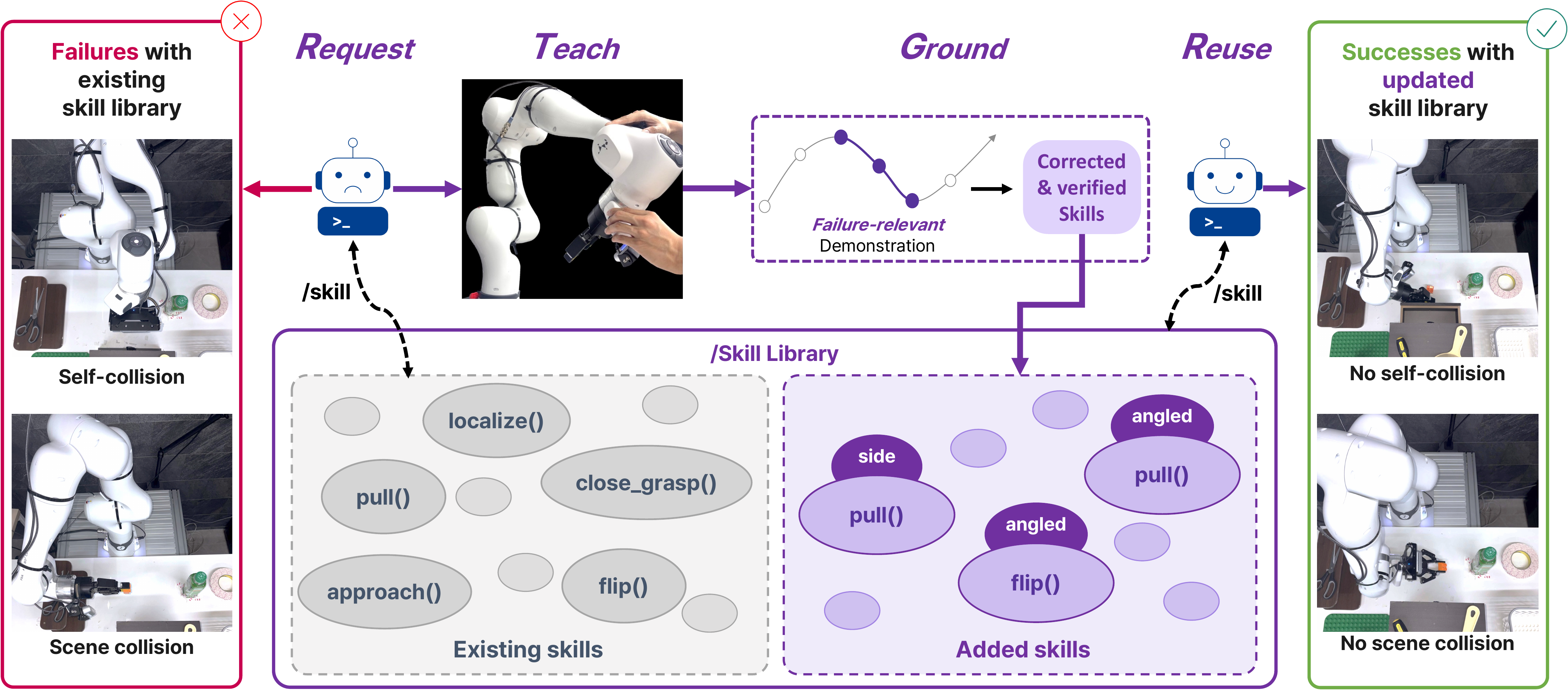}
\captionsetup{hypcap=false}
\captionof{figure}{\textbf{RTGR overview.}
The LLM-based coding agent first attempts a robotic task using its existing skills and code.
\textbf{Request:} When autonomous attempts fail, the coding agent requests
kinesthetic teaching for the failed task segment.
\textbf{Teach:} A person physically guides the robot through that segment,
providing measured robot motion.
\textbf{Ground:} Selected failure-relevant motions guide correction of the existing
skills and code. Execution is adapted to the current scene and tested autonomously.
\textbf{Reuse:} The validated skills and code are stored and reused with later
inputs to perform similar motions even in new situations.}
\label{fig:teaser}
\end{minipage}
\par\vspace{\textfloatsep}
}]

\begin{table}[!tbp]
\centering
\begin{minipage}[t]{\columnwidth}
\vspace{0pt}
\centering
\includegraphics[width=\linewidth]{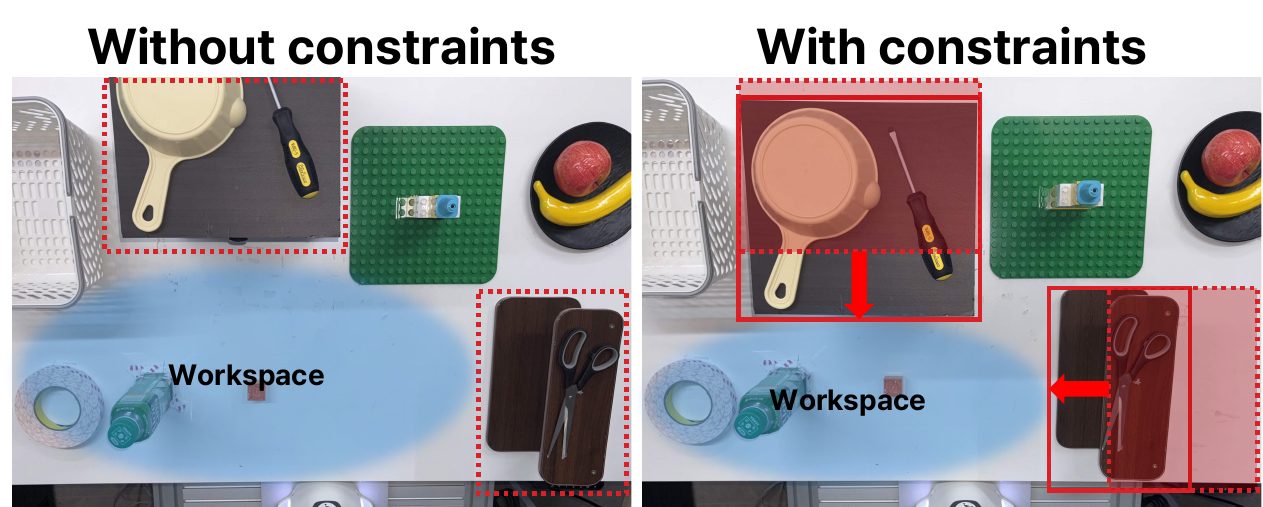}
\par\vspace{4pt}
\captionsetup{hypcap=false}
\captionof{figure}{\textbf{Example of physical constraints from workspace.}
Compared with the left setup, the drawer and the two-tier table are each
moved closer to the workspace (blue region) in the right setup. Arrows indicate their movement toward the workspace.}
\label{fig:physical_constraints}
\end{minipage}
\par\vspace{6pt}
\centering\small
\setlength{\tabcolsep}{3pt}
\renewcommand{\arraystretch}{1.12}
\caption{\textbf{Task success of ASPIRE~\cite{aspire} during autonomous skill acquisition.}
ASPIRE's
task successes over three sequential episodes per task/condition. Without constraints, successful executions yield
skill acquisition; with constraints, no task succeeds within these three episodes. This suggests that autonomous trials alone may be insufficient to acquire the required motions.}
\label{tab:real_results}

{\renewcommand{\arraystretch}{0.85}
\begin{tabular*}{\columnwidth}{@{\extracolsep{\fill}}lcc@{}}
\toprule
\multicolumn{1}{c}{\multirow{2}{*}{Task}} & \multicolumn{2}{c}{Task successes ($n/3$)} \\
\cmidrule(l){2-3}
 & \shortstack{Without\\constraints} & \shortstack{With\\constraints} \\
\midrule
T1: Upper drawer opening & \colorbox{teal!10}{\makebox[1.05cm]{\strut\textbf{3/3}}} & \colorbox{orange!12}{\makebox[1.05cm]{\strut\textbf{0/3}}} \\
T2: Lower drawer opening & \colorbox{teal!10}{\makebox[1.05cm]{\strut\textbf{1/3}}} & \colorbox{orange!12}{\makebox[1.05cm]{\strut\textbf{0/3}}} \\
T3: LEGO flipping & \colorbox{teal!10}{\makebox[1.05cm]{\strut\textbf{2/3}}} & \colorbox{orange!12}{\makebox[1.05cm]{\strut\textbf{0/3}}} \\
\bottomrule
\end{tabular*}
}

\end{table}

\begin{abstract}
{LLM-based coding agents operate robots by automatically generating, executing, and reusing skill code. It discovers the useful motion skill through trial and error.
However, there are challenges in real-world scenarios, where
obstacles and the robot's own physical constraints require
specific motions that agents struggle to discover.
In this case, human's direct physical guides to the robot can be a direct supervision as
Kinesthetic teaching, but demonstrating an entire task is labor-intensive and yields scene-specific trajectories, \ie, overfit.
To effectively leverage Kinesthetic teaching, we present \method (Request, Teach, Ground, and Reuse), an agentic framework that requests teaching for failed task segments and converts measured robot motion into reusable skill code. Candidate motions undergo planning and collision checks before execution; repeated planning refusals trigger a demonstration request for the failed action. \method encodes demonstrated relative motion in callable skill functions, separating stored motion measurements from scene-dependent inputs. These functions generate motion targets from current observations while preserving the measured motion relations. The resulting skills are validated through autonomous execution and stored for reuse. In real-world experiments, \method substantially improves task success under physical constraints and enables the reuse of learned skills across novel placements and objects.
\ProjectPage
}
\end{abstract}

\section{Introduction}
\label{sec:intro}
Coding agents iteratively write, execute, and revise code in response to feedback~\cite{swe_agent,reflexion,self_debugging}. In robotics, Code as Policies~\cite{code_as_policies} and CaP-X~\cite{capx} integrate pretrained knowledge with perception and control via executable programs, enabling robots to perform a wide range of manipulation tasks. ASPIRE~\cite{aspire} accumulates reusable skills from execution experience, facilitating the application of earlier solutions to subsequent tasks. Collectively, these methods allow robot agents to leverage both pretrained knowledge and experiential learning from prior tasks.

Although these capabilities establish a solid foundation for robot behavior, existing skills may still fail when encountering novel situations~\cite{vocal_sandbox,aspire}. Even when the task goal remains unchanged, obstacles, limited space, and the robot's physical constraints may make a standard strategy infeasible, requiring the robot to adapt its approach or manipulation motion. These motions must be feasible for the robot within the specific environment, but they are often challenging to identify through autonomous trial and error alone. \Fref{fig:physical_constraints} presents a representative scene both in the absence and presence of physical constraints. \Tref{tab:real_results} demonstrates this limitation: ASPIRE succeeds in unconstrained scenarios but fails in all three skill-acquisition episodes for each constrained task. This observation prompts a central question: \emph{How can a robot coding agent acquire the missing motion skills and reuse them in new situations?}

In this work, we focus on kinesthetic teaching to help robots acquire motions that autonomous attempts have not discovered. A person physically guides the robot through a difficult action, providing trajectories and poses recorded on the robot itself~\cite{akgun2012kinesthetic}. This approach draws inspiration from targeted support in scaffolding~\cite{wood1976tutoring} and the role of perceptual and motor experience in grounded cognition~\cite{barsalou2008grounded}.

This teaching approach presents two primary challenges. First, demonstrating an entire task is inefficient if the agent fails on only a single action or a short segment of the trajectory. Second, a recorded trajectory is specific to the original teaching scene, whereas effective reuse requires adapting actions to the current scene and robot state~\cite{mimicgen}. Teaching should therefore be requested only for the action that the agent cannot find through autonomous attempts, and the demonstrated motion should be stored relative to the grasp, so that it can be replayed in new scenes while scene-dependent quantities are re-estimated from new observations.

We introduce \method (Request, Teach, Ground, and Reuse), shown in \Fref{fig:teaser}. \textbf{Request:} The agent checks candidate motions using planning and collision checks prior to execution on the real robot. If these checks repeatedly reject a manipulation goal, the agent requests a demonstration specifically for the failed action. \textbf{Teach:} A human physically guides the robot through the failed action, and the resulting gripper motion is recorded relative to the grasp. \textbf{Ground:}
This relative motion is encoded into a skill function that replays the motion from wherever the object is grasped. The grasp is estimated from current observations and adjusted if a path is rejected, and the resulting skill is tested autonomously on the task.
\textbf{Reuse:}
Only validated skills are stored and reused in other settings without additional teaching.

Our real-world evaluation examines task success under physical constraints and skill reuse across new placements and objects.
We compare \method with ASPIRE under standard and higher autonomous trial budgets, Raw data, ENCORE~\cite{encore}, and detailed text guidance.
\method improves task success over the comparison methods and transfers acquired skills to new layouts and objects. These results support the value of converting demonstrated robot motion into reusable skills and code beyond additional autonomous attempts or detailed instructions.
Our contributions are:
\begin{itemize}[leftmargin=*,itemsep=1pt,topsep=2pt]
\item We introduce \method to request kinesthetic teaching for failed segments, ground demonstrations in executable skills, and reuse them across scenarios.
\item We ground the demonstrated motion, stored relative to the grasp, in reusable skill code that keeps the measurements fixed while adapting scene inputs through agent reasoning and planning feedback.
\item
Real-world experiments show that \method achieves 80\%--100\% success across all tasks and layout and object conditions, outperforming every baseline, including more autonomous trials, raw demonstrations, a demonstration-to-code method, and detailed text guidance, with large gaps in new layouts.
\end{itemize}

\section{Related Work}
\label{sec:related}
\paragraph{Robot Coding Agents and Skill Reuse}
Robot programming has traditionally required expertise in both software and motion design~\cite{lozanoperez1983robot}.
LLMs lower this barrier by writing executable programs that connect language-based reasoning to robot perception and control~\cite{code_as_policies,progprompt}.
One line of work generates such a program, or spatial constraints that guide motion, anew for each task~\cite{code_as_policies,voxposer,rekep,omnimanip,seam}.
Robot coding agents go further by closing the loop of program execution, result inspection, and code revision from feedback~\cite{capx,rats,aspire,rax,agp}.
Some of these agents also distill successful executions into a library of validated and reusable skills~\cite{capx,rats,aspire,rax}.
When a library is built through autonomous execution alone, it can remain sparse in skills for constrained settings, where avoiding obstacles and self-collisions demands motions that are difficult to discover through trial and error.
Human demonstrations can convey such motions directly, yet recent agents use them as up-front specifications from which a program is written and refined for each demonstrated task~\cite{rapid,encore}.
In contrast, we use a demonstration as a targeted correction to an existing skill rather than as a task specification.
The corrected skills and code return to the library after autonomous validation, where later tasks reuse them.

\paragraph{Learning from Demonstration}
Learning from demonstration acquires robot skills from human guidance~\cite{argall2009survey,ravichandar2020recent}, including kinesthetic teaching, in which a person physically guides the robot~\cite{akgun2012kinesthetic,li2025demonstration}.
A demonstration, however, is recorded in a single scene, whereas the robot must act in novel scenes.
One line of work therefore adapts the demonstrated motion to new target object poses and shapes~\cite{ditto,mimicgen,cpgen,affordgen}, while another converts demonstrations into executable robot programs~\cite{demo2code,nesycr,rapid,encore}.
In both lines, a key challenge is deciding \emph{which information} in a demonstration should be retained for execution.
The first line carries over the demonstrated trajectory, whole or in its interaction segments, by transforming it to the new objects.
The second derives programs from task-level summaries~\cite{demo2code}, object-level effects and constraints~\cite{rapid}, or structured keyframes and recorded trajectories~\cite{encore}.
Our \method instead grounds robot-measured TCP motion relative to the grasp in reusable skill code.
It keeps the stored measurements fixed while adapting scene-dependent inputs and regenerating paths under collision checks.

\paragraph{Interactive Human Assistance}
Robots may recover from execution failures autonomously~\cite{phoenix,flare} or ask a person for help.
Such requests differ in what they seek: clarification of an ambiguous instruction~\cite{knowno}, or a demonstration once the robot cannot proceed on its own~\cite{vocal_sandbox,tgl,recova}.
What is kept from the help differs as well: some methods distill it into knowledge, guidance, or skill abstractions that the agent consults in later tasks~\cite{droc,zhou2025hitl,waa,tgl}, but leave the motion to be regenerated.
Others preserve the corrected motion itself, by fitting or updating a movement model from physical guidance~\cite{calinon2007incremental,knauer2025interactive,vocal_sandbox} or by adding demonstrations to a policy's training data~\cite{recova}.
Our \method also requests help after a failure, and its request names the failed segment so that the person guides the robot through \emph{that} part alone.
It preserves the taught motion as explicit measurements in reusable skill code, rather than fitting a movement model or updating a policy. During reuse, the agent adjusts scene inputs while keeping the stored code and measurements fixed.

\section{RTGR: Request, Teach, Ground, and Reuse}
\label{sec:method}

For an action that the agent fails to perform, \method requests kinesthetic teaching and converts the motion measured from the human demonstration into reusable skill code. The resulting skill stores how the gripper moved after grasping the object in the demonstration, and reapplies this motion from the object and grasp observed in the current scene. After teaching, the agent reruns the task on its own with the new skill, and the skill is stored for reuse only if the task succeeds.
We first describe the framework, followed by Request and Teach, Grounding, and Skill Storage and Reuse (Algorithm~\ref{alg:rtgr}).

\begin{figure*}[!tbp]
\centering
\includegraphics[width=\linewidth]{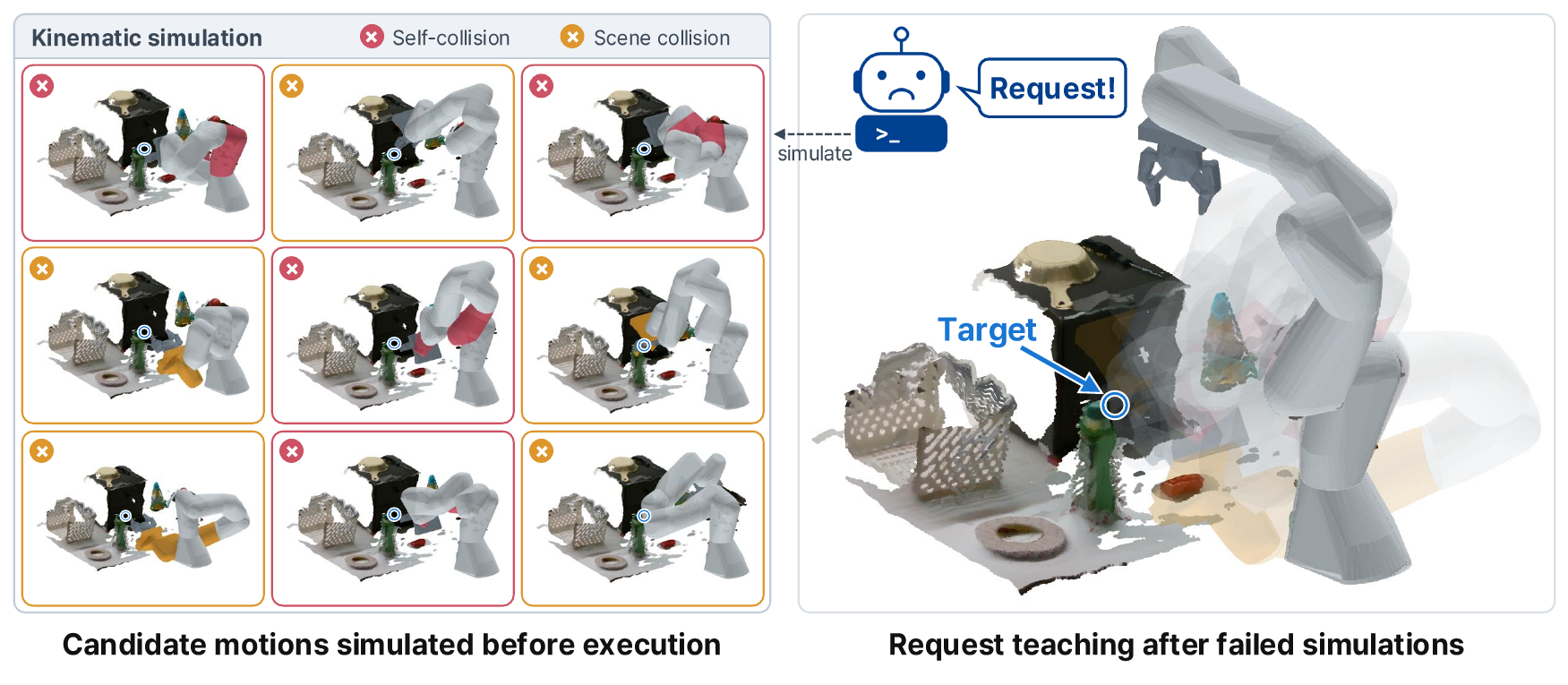}
\caption{\textbf{Requesting teaching after collision rejections.}
Before moving the robot, the agent considers alternative approaches, which are screened for self- and scene-collisions.
Repeated rejections trigger
a teaching request.
Blue circles mark the target handle; red-/yellow-colored manipulator links on the left figure highlight predicted collisions.
Transparent and opaque poses illustrate rejected candidates and
the current observed posture, respectively.}
\label{fig:method}
\end{figure*}

\subsection{Preliminaries}
\label{sec:preliminaries}

A coding agent receives natural-language task instructions and robot APIs for perception, motion planning, and control. At each step, it observes the current state $s$, comprising RGB-D observations and robot state, and generates code that calls these APIs and skills retrieved from a library $\mathcal L$. An execution history of API calls, observations, and feedback guides subsequent code revisions. During learning, the agent can either adapt the scene-dependent inputs passed to a skill or revise the surrounding execution code. The APIs and model weights remain fixed; reusable skills are stored in $\mathcal L$.

This iterative process refines code through autonomous attempts and execution feedback, without additional demonstrations. Under physical constraints, these attempts may fail to discover a feasible motion. \method addresses this limitation by requesting a demonstration for the failed interaction.

\subsection{Request and Teach}
\label{sec:request}\label{sec:setup}\label{sec:overview}\label{sec:selection}

\paragraph{Request}
During skill acquisition, the agent checks each candidate motion in a virtual model of the scene before executing it on the real robot, using scene geometry reconstructed from RGB-D observations and a CAD-based robot model (\Fref{fig:method}). The planner uses inverse kinematics (IK) to find joint configurations for target end-effector poses and generates a candidate joint path $\tau$.
A self- and scene-collision checker $g_{\mathrm{collision}}(\tau,s)$, implemented with cuRobo~\cite{curobo}, then accepts or rejects $\tau$ in the current state $s$.
These checks do not predict physical effects, such as whether a drawer opens, but they avoid spending real-robot time, scene resets, and collision risk on motions predicted to fail. Only paths that pass both checks are executed.

\method requests teaching after $n$ planning refusals for the same goal before the first demonstration. The agent describes the failed action, observed failure, and intended effect, requesting a demonstration of only that action.

\begin{figure}[!tbp]
\centering
\includegraphics[width=\columnwidth]{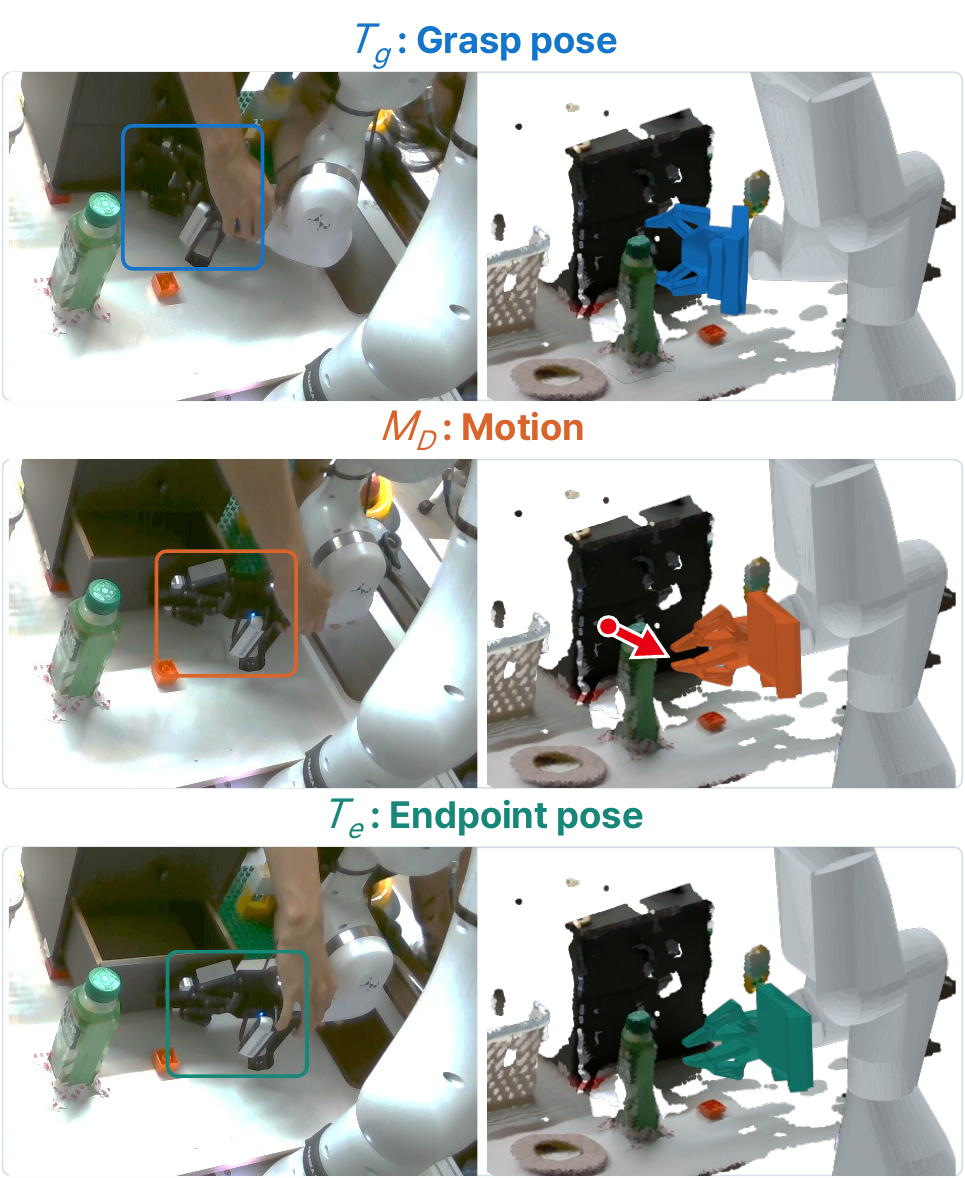}
\caption{\textbf{Partial kinesthetic teaching.}
Representative RGB frames and measured robot poses illustrate the grasp reference $T_g$, pulling motion $M_D$, and endpoint $T_e$.
Matching colors highlight the gripper and motion.
The RGB frames show the changing drawer state.}
\label{fig:kinesthetic_teaching}
\end{figure}

\paragraph{Teach}
A human physically guides the robot through the requested action (demonstration $D$) while the robot records the pose of its tool center point (TCP), a reference point fixed to the end effector. From the manipulation segment, we keep $K+1$ TCP poses $T_0,\ldots,T_K\in SE(3)$ in time order, from the grasp reference $T_g=T_0$ to the endpoint $T_e=T_K$ (\Fref{fig:kinesthetic_teaching}). Absolute poses depend on where the object was during teaching, so we instead express each pose relative to the grasp as $\Delta T_k=T_g^{-1}T_k$; the resulting sequence, the relative motion $M_D$, describes how the gripper moved after grasping. We call this the gripper--object interaction, or simply the interaction:
\begin{equation}
\mathcal I_D=(T_g,M_D,T_e),\qquad M_D=(\Delta T_k)_{k=0}^{K}.
\label{eq:interaction}
\end{equation}

\subsection{Grounding Motion in Code}
\label{sec:system_procedure}\label{sec:verification}

The goal of grounding is to reproduce the human-demonstrated relative motion as closely as possible in a given scene. \method forms a candidate skill $f$ by binding $\mathcal I_D$ to a predefined target-pose computation, \texttt{GroundSkill} (\Fref{fig:taught_skills}). The agent first estimates from the observed state $s$ where to grasp the object, and the gripper approaches and closes at this target grasp $T_g^s$; superscript $s$ marks quantities computed from $s$. With the reached pose $T_r^s$ measured after closing, the skill applies $M_D$ step by step. For clarity, Eq.~\eqref{eq:grounded_relation} assumes $T_r^s=\bar T_g^s$, where $\bar T_g^s$ is the demonstrated grasp placed in the current scene:
\begin{equation}
T_k^s=T_r^s\,\widetilde{\Delta T}_k,\qquad k=0,\ldots,K,
\label{eq:grounded_relation}
\end{equation}
where $\widetilde{\Delta T}_k$ is $\Delta T_k$, optionally scaled. When the two poses differ, Fig.~\ref{fig:taught_skills} applies the motion in the reference frame $\bar T_g^s$; the supplementary material details this correction. The measured $T_g$, $M_D$, and $T_e$ are never changed.

When a path is rejected, the agent changes how $M_D$ is applied, not $M_D$ itself. As in the request stage (\cref{sec:request}), IK and collision checks screen the paths to both the grasp target and the manipulation targets before execution. On rejection, the agent changes the target grasp $T_g^s$ or the motion scale in $\widetilde{\Delta T}_k$ and recomputes the targets; the checks provide feedback, while the agent decides the adjustment. During skill acquisition, the agent may also revise the surrounding execution code.

\subsection{Skill Storage and Reuse}
\label{sec:reuse}\label{sec:skill_representation}

\method stores a skill only after it is validated, and reuses it in new scenes without further teaching. After teaching, the operator restores the initial task state, and the agent reruns the whole task autonomously with the candidate skill $f$, assessing the intended effect from fresh observations. After operator-confirmed task success, only a candidate used and validated during the rerun is stored with $\mathcal I_D$ in $\mathcal L$. In a new scene, a fresh agent retrieves $f$, estimates the target grasp $T_g^s$ from the observed state, and applies $M_D$ from the reached grasp as in \cref{sec:system_procedure}. The stored code and $\mathcal I_D$ remain unchanged; only the grasp and the motion scale are adapted.

\begin{algorithm}[!tbp]
\small\DontPrintSemicolon\LinesNumbered
\SetKwBlock{RTGRrequest}{Request}{}
\SetKwBlock{RTGRteach}{Teach}{}
\SetKwBlock{RTGRground}{Ground}{}
\SetKwBlock{RTGRreuse}{Reuse}{}
\SetKw{Continue}{continue}
\KwIn{Task, agent $\mathcal A$, library $\mathcal L$, threshold $n$, learning or reuse mode}
\csname algocf@seteveryparnl\endcsname{\relax}
\textbf{Notation:} $f_{\mathrm{grasp}},f_{\mathrm{manipulation}}$: stages of skill $f$; $\theta$: inputs; $\tau$: joint path; $g_{\mathrm{collision}}$: collision check; $\mathcal I_D$: measurements. \texttt{GroundSkill}: binds $\mathcal I_D$ (\Fref{fig:taught_skills}); \texttt{CloseGripper}: closure; \texttt{ReadTCP}: measured $T_r^s$.\par\smallskip
\setcounter{AlgoLine}{0}
\csname algocf@seteveryparnl\endcsname{\nl}
Initialize history $H$; load frozen skills in reuse mode\;
\While{\texttt{true}}{
  \lIf{the operator stops}{\textbf{break}}
  $s\leftarrow\texttt{Observe}()$\;
  \RTGRrequest{
    \If{teaching is enabled and \cref{sec:request} triggers}{

      Issue request; $\mathcal A$ describes the failed interaction; update $H$\;
    }
  }
  \RTGRteach{
    \If{a new teaching request is issued}{
      Record $D$; extract $\mathcal I_D$ by Eq.~\eqref{eq:interaction}\;
    }
  }
  \RTGRground{
    \If{a new demonstration is recorded}{
      $f\leftarrow\texttt{GroundSkill}(\mathcal I_D)$\;
      Confirm reset; restart the task; \Continue\;
    }

    $\mathcal A$ selects the next action and stage\;
    \eIf{the action calls a taught skill $f$}{
      \lIf{manipulation lacks measured $T_r^s$ for this grasp}{stage $\leftarrow$ grasp}
      $\theta\leftarrow\mathcal A.\texttt{adapt}(s,H,f)$\;
      \lIf{grasp stage}{$\tau\leftarrow\texttt{Plan}(f_{\mathrm{grasp}}(\theta),s)$}
      \lIf{manipulation stage}{$\tau\leftarrow\texttt{Plan}(f_{\mathrm{manipulation}}(\theta),s)$}
      \eIf{planning succeeds and $g_{\mathrm{collision}}(\tau,s)=\texttt{pass}$}{
        $\texttt{Execute}(\tau)$\;

        \lIf{grasp approach completes}{$\texttt{CloseGripper}()$; $T_r^s\leftarrow\texttt{ReadTCP}()$}
      }{
        Record failure in $H$; \Continue\;
      }
    }{

      Ordinary API calls: execute motions only after planning and $g_{\mathrm{collision}}$ pass\;
    }%

    Assess effect from fresh observations; update $H$\;
    \lIf{task success is confirmed or $\mathcal A$ ends the attempt}{\textbf{break}}
    \lIf{learning and a candidate $f$ is available}{$\mathcal A$ revises code around $f$; $f,\mathcal I_D$ fixed}
  }
}
\RTGRreuse{
  \If{learning with a used, validated candidate $f$}{
    On operator-confirmed success, freeze $f,\mathcal I_D$ in $\mathcal L$\;
  }
  \If{a validated skill matches the new task}{
    Rerun the loop in reuse mode: frozen $f,\mathcal I_D$, new $\theta$, no teaching\;
  }
}
\caption{Request, Teach, Ground, and Reuse}
\label{alg:rtgr}
\end{algorithm}

\begin{figure*}[!tbp]
\centering
\includegraphics[width=\textwidth]{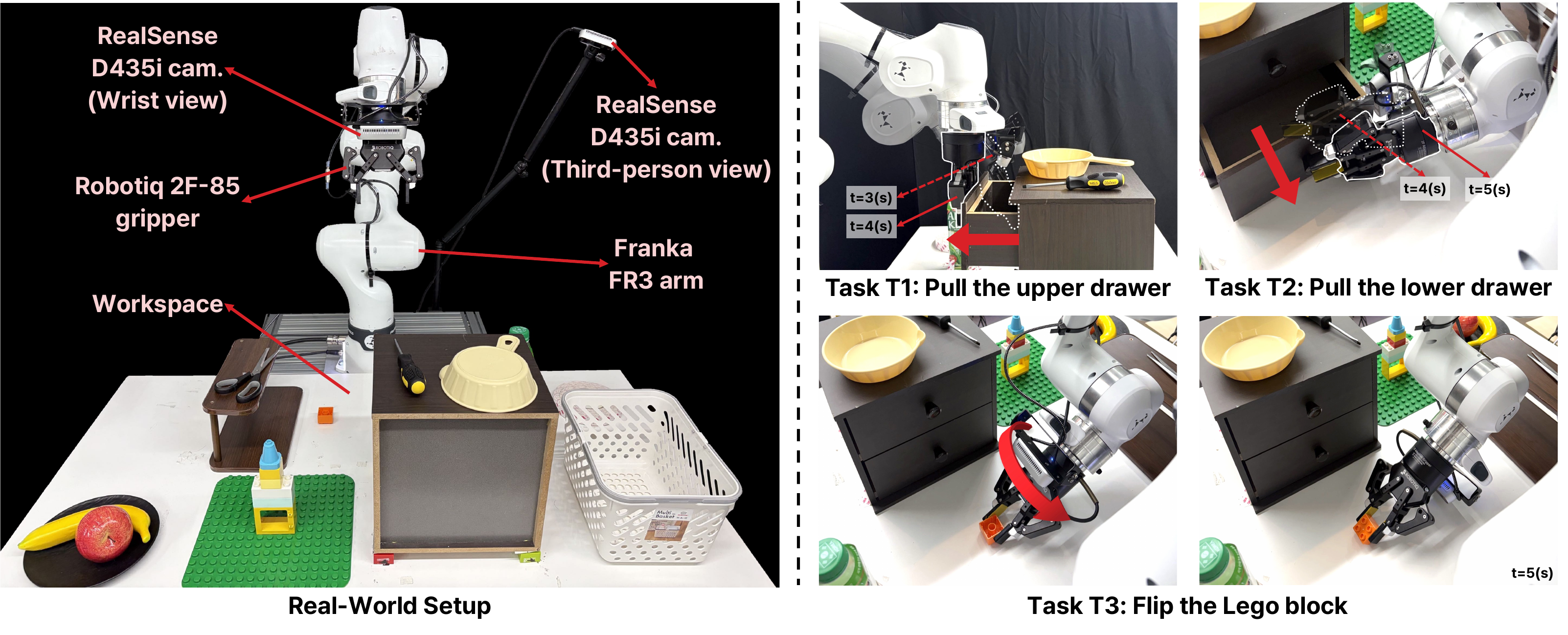}
\caption{\textbf{Real-world setup and tasks.}
Left: Our setup uses a Franka Research 3 arm, a Robotiq 2F-85 gripper,
and RealSense D435i cameras. Right: The three core tasks are upper drawer
opening (T1), lower drawer opening (T2), and LEGO block flipping (T3).
The highlighted motions illustrate wrist-angle adjustment, side approach,
and wrist rotation in the constrained settings. We use these tasks to
examine whether requested teaching provides motions that can be corrected
into reusable skills and code.}
\label{fig:real_setup}
\end{figure*}

\section{Experiments}\label{sec:experiments}
We evaluate \method on a real robot to answer three questions. (1) Does \method improve task success under physical constraints and transfer to new layouts and objects (\cref{sec:alternative_methods})? (2) Does the gain come from how teaching is converted into skill code, rather than from more autonomous trials (\cref{sec:teaching_methods})? (3) Can detailed text guidance replace kinesthetic teaching (\cref{sec:guidance_modality})? We first describe the setup (\cref{sec:exp_setup}).

\begin{table}[!tbp]
\centering\small
\setlength{\tabcolsep}{4pt}
\caption{\textbf{Task Success and Transfer.}
Success rates (\%) after independent skill acquisition under physical constraints and freezing. A--D combine the same/new layout and object. Object transfer uses Jenga (T1/T2) and a tin can (T3). RTGR achieves 80\%--100\% across all conditions. Gains over ASPIRE~\cite{aspire} vary by task. These results support generalization across layouts and objects.}
\label{tab:alternative_methods}
\begin{tabular*}{\columnwidth}{@{\extracolsep{\fill}}llcccc@{}}
\toprule
\multicolumn{2}{c}{} & \multicolumn{4}{c}{Success rate (\%)} \\
\multirow{2}{*}{Task} & \multirow{2}{*}{Method} & \multicolumn{2}{c}{Same layout} & \multicolumn{2}{c}{New layout} \\
\cmidrule(lr){3-4}\cmidrule(l){5-6}
 & & \footnotesize Same  (A) & \footnotesize New  (B) & \footnotesize Same  (C) & \footnotesize New  (D) \\
\midrule
\multirow{2}{*}{T1} & ASPIRE~\cite{aspire} & 20\% & 80\%  & 20\% & 80\% \\
 & \textbf{RTGR (ours)} & \textbf{100\%} & \textbf{100\%} & \textbf{100\%} & \textbf{100\%} \\
\midrule
\multirow{2}{*}{T2} & ASPIRE~\cite{aspire} & 0\% & 0\% & 0\% & 0\% \\
 & \textbf{RTGR (ours)} & \textbf{80\%} & \textbf{80\%} & \textbf{80\%} & \textbf{80\%} \\
\midrule
\multirow{2}{*}{T3} & ASPIRE~\cite{aspire} & 20\% & 0\% & 0\% & 0\% \\
 & \textbf{RTGR (ours)} & \textbf{80\%} & \textbf{100\%} & \textbf{80\%} & \textbf{100\%} \\
\bottomrule
\end{tabular*}
\end{table}

\begin{table}[!tbp]
\centering\small
\setlength{\tabcolsep}{3pt}
\caption{\textbf{Teaching methods and trial budget.}
Success rates (\%) in (A, C) after freezing. A/C use the same object in the same/new layout. ASPIRE$^{\dagger}$ uses 10 skill acquisition episodes; guidance methods acquire their own libraries. The three-episode ASPIRE reference is in \Tref{tab:alternative_methods}. RTGR values are reused from that table, not additional trials. Higher RTGR success rates in new layouts support the transfer benefit of its demonstration-to-code conversion.}
\label{tab:teaching_methods}\label{tab:learning_budget}
\begin{tabular*}{\columnwidth}{@{\extracolsep{\fill}}lccc@{}}
\toprule
 & \multicolumn{3}{c}{Success rate (\%) in (A, C)} \\
\cmidrule(l){2-4}
Method & T1 & T2 & T3 \\
\midrule
ASPIRE$^{\dagger}$~\cite{aspire} & (60\%, 60\%) & (0\%, 0\%) & (20\%, 20\%) \\
\midrule
Raw data & (80\%, 0\%) & (60\%, 0\%) & (40\%, 20\%) \\
ENCORE~\cite{encore} & (80\%, 20\%) & (0\%, 0\%) & (20\%, 20\%) \\
\textbf{RTGR (ours)} & (\textbf{100\%}, \textbf{100\%}) & (\textbf{80\%}, \textbf{80\%}) & (\textbf{80\%}, \textbf{80\%}) \\
\bottomrule
\end{tabular*}
\end{table}

\subsection{Experimental Setup}
\label{sec:exp_setup}
\paragraph{Implementation details}
Our real-world setup consists of a Franka Research 3 arm with a Robotiq 2F-85 gripper and fixed and wrist-mounted RealSense D435i RGB-D cameras (\Fref{fig:real_setup}, left). We use GPT-6 Astra~\cite{openai_gpt6_astra} with low reasoning effort as the LLM agent. All methods use the same robot APIs for perception, motion planning, and control, built on SAM3~\cite{sam3}, Mink~\cite{mink}, and cuRobo~\cite{curobo}. We adapt ASPIRE's public real-world implementation~\cite{aspire} to our hardware and use it as the main baseline for autonomous skill acquisition without human teaching. We evaluate three tasks under physical constraints, each requiring a specific motion: upper drawer opening with an adjusted wrist angle (T1), lower drawer opening from the side (T2), and LEGO flipping with wrist rotation (T3) (\Fref{fig:real_setup}, right).
We set the teaching-request threshold to $n=10$ planning refusals. Threshold details and analysis are provided in the supplement.

\begin{figure}[!tbp]
\centering
\includegraphics[width=\linewidth]{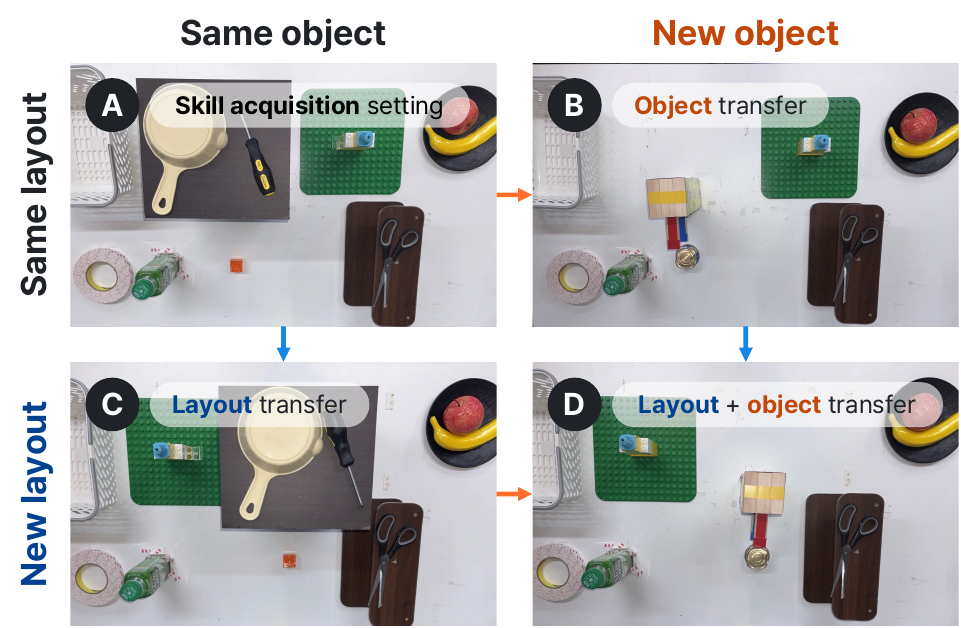}
\caption{\textbf{Evaluation conditions.}
Example scenes for the four conditions in \Tref{tab:alternative_methods},
defined relative to skill acquisition setting. Rows vary the layout and columns
vary the object: the same layout and object (A), the same layout with a
new object (B), a new layout with the same object (C), and a new layout
and object (D).
With a new object, T1/T2 use Jenga pulling and T3 uses
tin-can flipping.}
\label{fig:exp_config}
\end{figure}

\paragraph{Skill acquisition and evaluation protocol}
Skill libraries are acquired independently for each method under physical constraints, ensuring that neither skills nor execution histories are shared across methods. Once acquired, the libraries and their corresponding code are frozen for evaluation. Evaluation is conducted under four conditions relative to skill acquisition (\Fref{fig:exp_config}): A keeps both the layout and the object, B changes only the object, C changes only the layout, and D changes both. The new objects are a Jenga block for T1 and T2, and a tin can for T3. Each method is evaluated over five trials for each task and condition. Prior to each trial, both the scene and the agent's conversation are reset, preventing evaluation experience from carrying over between trials. During evaluation, the agent may generate execution code and set skill arguments from current observations, but receives no additional teaching and cannot modify the stored skill library or function definitions. Task-specific success criteria are detailed in the supplementary material.

\subsection{Task Success and Transfer}
\label{sec:alternative_methods}

\begin{figure}[t]
\centering
\includegraphics[width=\columnwidth]{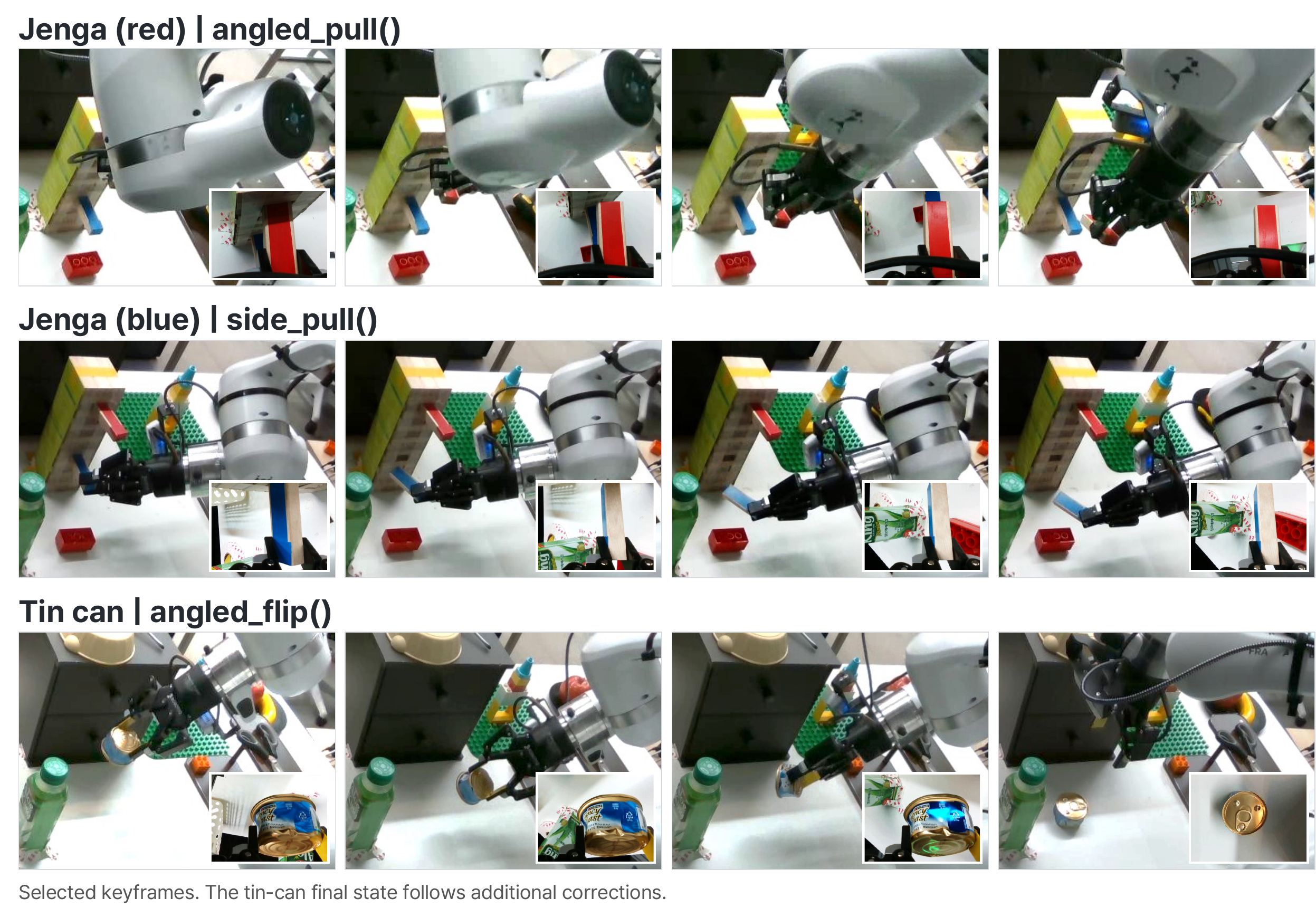}
\caption{\textbf{Cross-object transfer rollouts.} Red and blue Jenga pulling (top two rows) and tin-can flipping (bottom), from left to right with wrist-view insets. The blue-block instruction specifies the learned pulling skill in the second row.}
\label{fig:transfer_rollouts}
\end{figure}

\begin{figure}[t]
\centering
\includegraphics[width=\columnwidth]{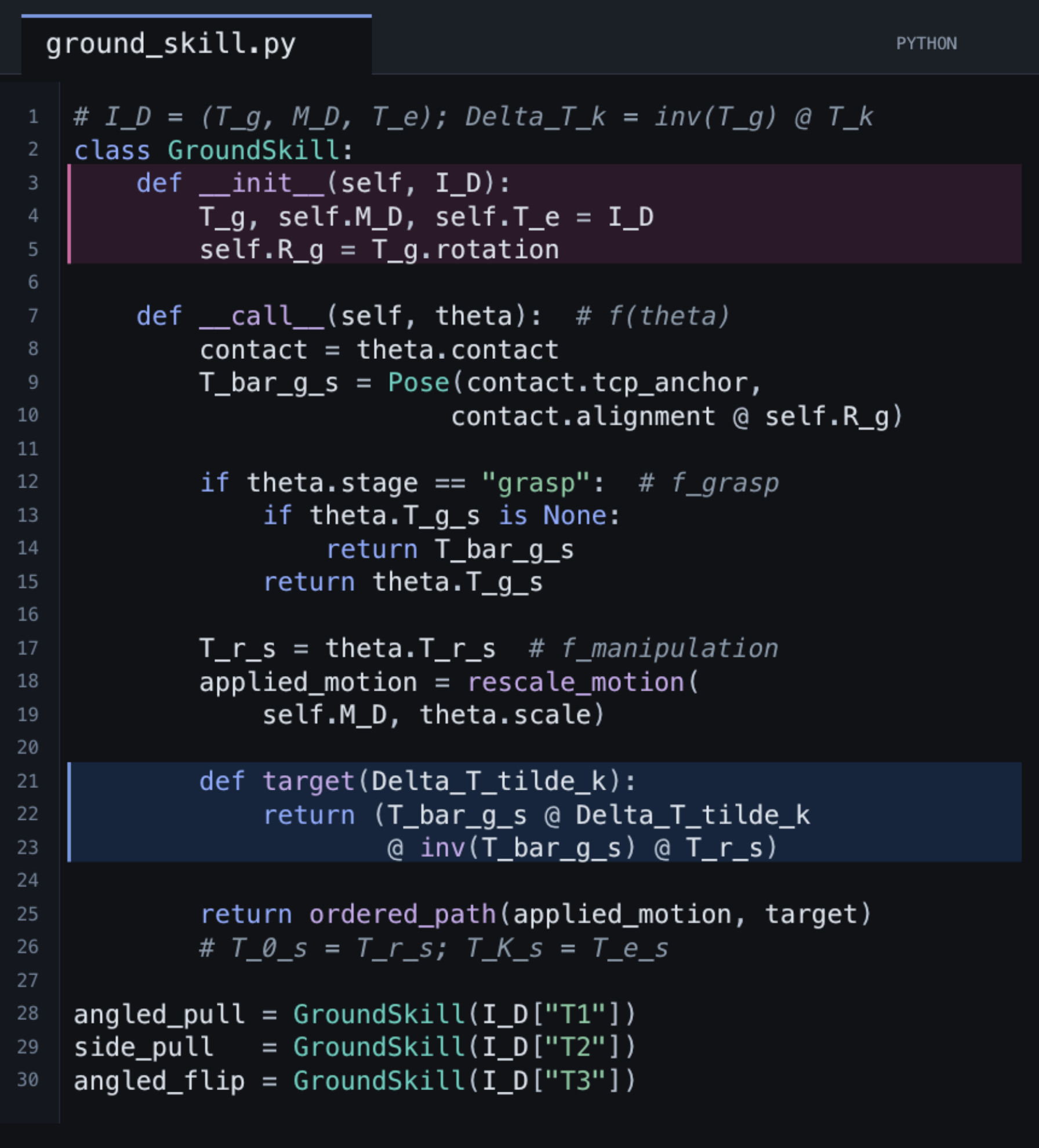}
\caption{\textbf{Shared grounding computation.} The three taught skills in \Fref{fig:transfer_rollouts} are instances of this one function and differ only in the measured $\mathcal I_D$ (magenta). Reuse in new layouts and objects changes only the inputs $\theta$, not this code or $\mathcal I_D$. Current contact geometry defines the reference grasp $\bar T_g^s$; lines 21--23 (blue) reduce to Eq.~\eqref{eq:grounded_relation} when $\bar T_g^s=T_r^s$. \texttt{rescale\_motion} scales translation and successive rotation increments; \texttt{ordered\_path} returns TCP targets. Planning, collision checks, and execution occur outside this function.}

\label{fig:taught_skills}
\end{figure}

We evaluate the success rate of \method and the transferability of its skills to new scenes (\Tref{tab:alternative_methods}). \method succeeds in 80\%--100\% of trials across T1--T3 under all four conditions, including new layouts and objects. \Fref{fig:transfer_rollouts} shows rollouts with new objects, and \Fref{fig:taught_skills} illustrates the common computation used by demonstration-specific skills. Because the stored relative motion is unchanged and only scene inputs are re-estimated, the same skill applies to a new layout or object that requires a similar motion.

\subsection{Failure Analysis}
\label{sec:failure_analysis}
\begin{figure}[t]
\centering
\includegraphics[width=\columnwidth]{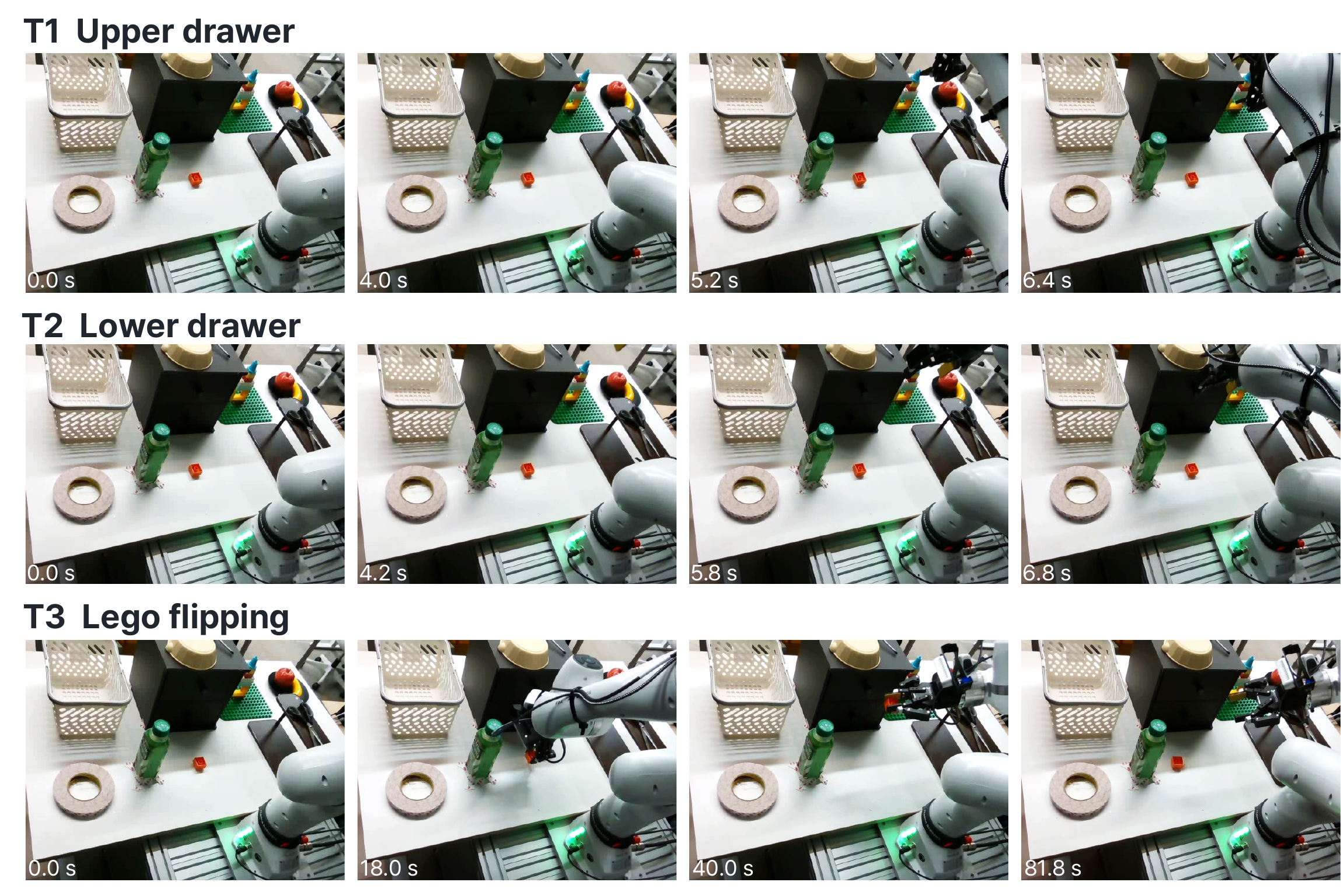}
\caption{\textbf{ASPIRE failure cases.} T1--T3 are shown from top to bottom, with frames ordered by time. Self-collision checks reject drawer motions in T1/T2; scene-collision checks reject the placement candidate in T3.}
\label{fig:aspire_failure_cases}
\end{figure}

To identify where autonomous attempts fail under physical constraints, we examine ASPIRE's execution traces in \Fref{fig:aspire_failure_cases}. In T1 and T2, candidate motions toward the drawer handle are rejected by self-collision checks, preventing a successful pull. In T3, ASPIRE uses a vertical grasp and attempts a large placement motion rather than a 180-degree gripper rotation. The placement candidate is rejected by scene-collision checks, leaving the block unflipped. Here, collision refers to a planning rejection rather than an observed physical impact.

\subsection{Teaching and Trial Budget}
\label{sec:teaching_methods}\label{sec:learning_budget}
To evaluate the effectiveness of RTGR's teaching-to-code conversion, we compare Raw data, ENCORE~\cite{encore}, and RTGR using the same coding-agent model and robot tools (\Tref{tab:teaching_methods}). Raw data provides teaching videos and robot states without RTGR's Ground instructions or grounding functions. We reproduce ENCORE on our robot interface, providing keyframes selected from end-effector direction changes and gripper transitions, together with recorded trajectories, for agent-led code generation and revision. RTGR binds measured motion relations to callable functions with scene-dependent inputs. Each method independently acquires and freezes its library before evaluation in A and C. RTGR achieves higher success rates in both layouts, with a larger advantage after layout changes. These results support RTGR's complete conversion procedure for acquiring skills and code that transfer to new layouts.

We further test whether a larger autonomous trial budget can match RTGR's success rates by extending ASPIRE's skill acquisition from three to ten episodes and evaluating the resulting library in A and C (\Tref{tab:teaching_methods}). RTGR receives one kinesthetic demonstration per task; its independently acquired library and evaluation results remain unchanged. The larger budget improves ASPIRE on T1, but its success rates remain below RTGR across all
tasks. These results show that increasing autonomous trials alone does not match RTGR's teaching-based skill acquisition within this budget.

\noindent\textbf{Why Does Teaching Help Where More Trials Do Not?} One way to view autonomous trial and error is as sampling motions from the agent's prior over code and parameters. Under constraints, feasible motions may receive little probability under this prior. Increasing ASPIRE's acquisition budget from three to ten episodes improves T1 but leaves T2 and T3 nearly unchanged (\cref{tab:alternative_methods,tab:teaching_methods}). A demonstration supplies one feasible action directly, narrowing uncertainty over the measured motion relation while leaving scene inputs and joint paths to be re-estimated from current observations. This view is an interpretation rather than a formal model, since the agent does not maintain a calibrated posterior.

\subsection{Guidance Modality Comparison}
\label{sec:guidance_modality}
\begin{table}[!tbp]
\centering\small
\setlength{\tabcolsep}{3pt}
\caption{\textbf{Guidance modality comparison.}
Success rates (\%) in (A, C); A/C use the same
object in the same/new layout. Text guidance provides a detailed instruction
at evaluation with the library frozen.
}
\label{tab:guidance_modality}
\begin{tabular*}{\columnwidth}{@{\extracolsep{\fill}}lccc@{}}
\toprule
 & \multicolumn{3}{c}{Success rate (\%) in (A, C)} \\
\cmidrule(l){2-4}
Method & T1 & T2 & T3 \\
\midrule
ASPIRE~\cite{aspire} & (20\%, 20\%) & (0\%, 0\%) & (20\%, 0\%) \\
Text guidance~\cite{anthropic_fable52} & (20\%, 20\%) & (0\%, 0\%) & (20\%, 20\%) \\
\textbf{RTGR (ours)} & (\textbf{100\%}, \textbf{100\%}) & (\textbf{80\%}, \textbf{80\%}) & (\textbf{80\%}, \textbf{80\%}) \\
\bottomrule
\end{tabular*}
\end{table}

To investigate whether detailed text guidance can match RTGR's kinesthetic teaching, we compare task success rates in A and C (\Tref{tab:guidance_modality}).
Claude Code with Fable~5.2~\cite{anthropic_fable52} at Low effort receives robot states, tool results, and fixed/wrist RGB frames from ASPIRE's three failed skill acquisition episodes, without kinesthetic recordings. It generates one instruction per task specifying approach poses, motion steps, grasp checks, and recovery. We freeze the text-guidance library and provide the instruction during evaluation. Text guidance achieves 0\%--20\% success, whereas RTGR achieves 80\%--100\% in both layouts. These results suggest that converting robot motion measured through kinesthetic teaching into reusable skills provides benefits beyond detailed instructions derived from failed executions. The full instructions
are provided in the supplementary material.

\section{Conclusion}

We present \method, an agentic framework in which a robot coding agent requests kinesthetic teaching only for the action it cannot find on its own. Before acting on the real robot, the agent checks candidate motions in a virtual model of the scene reconstructed from RGB-D observations, and requests a demonstration of an action only after repeated rejections. The demonstrated relative motion is fixed in skill code and replayed from the grasp in each new scene, while the approach and object positions are re-estimated from current observations. In real-world experiments under physical constraints, \method substantially improves task success over autonomous skill acquisition and reuses learned skills across new layouts and objects. These results suggest that brief, targeted physical guidance can supply motions that autonomous trial and error does not discover, and turn them into skills that remain useful beyond the teaching scene.

\para{Limitations and future directions}
Our evaluation covers a single-arm robot and three constrained tasks with five trials per condition. Kinesthetic teaching also requires a human to be present and to physically guide the robot for each request. Extending \method to learn from videos of humans performing a task, such as instructional videos, rather than from motion recorded on the robot, could make teaching more scalable. Such videos do not guarantee motions that the robot can execute, so planning, collision checks, and autonomous validation would become even more important.

\section*{LLM Usage Statement}
We used Codex (OpenAI) and Claude (Anthropic) as an assistant during research and writing.
During research, it supported literature review, implementation, and analysis.
During writing, it was used for language refinement and feedback on drafts.
LLMs (GPT-6 Astra, OpenAI; Claude Code, Anthropic) also serve as components of the evaluated methods, as described in \cref{sec:experiments}. All LLM-assisted outputs were reviewed and verified by the authors, who take full responsibility for the content of this paper.
\end{document}


\maketitlesupplementary
\raggedbottom
{\setcounter{tocdepth}{2}\small\tableofcontents\par}
\noindent\rule{\columnwidth}{0.4pt}
\section{Supplementary video}
\label{sec:videos}
The video has four parts. The overview follows one skill through Request, Teach, Ground, and Reuse. \emph{Baseline without teaching} shows the baseline on T1--T3 without and with physical constraints. In main Fig.~9, self-collision checks reject planned drawer motions in T1 and T2, and a scene collision check rejects the placement in T3. \emph{RTGR skill acquisition} follows each task from the failed action through the teaching request, kinesthetic teaching and autonomous validation. \emph{RTGR skill reuse} shows each skill in a new layout and on a new object, where the agent combines taught skills with the baseline's basic skills (e.g., grasping and moving) as needed.

\section{Additional quantitative results}
\subsection{Do intermediate poses help a robot reuse a taught motion?}
\label{sec:ablation}
Table~\ref{tab:ablation} compares the two variants on the acquisition object in the same layout (A) and a new layout (C). They share the demonstration, \texttt{GroundSkill} computation and execution tools. For Grasp + endpoint, the controller interpolates position and orientation between the scene targets computed from the demonstrated grasp $T_g$ and endpoint $T_e$. RTGR also supplies the intermediate poses in the demonstrated relative motion $M_D$ (main Eq.~(1)).

With only the grasp and endpoint poses as targets, the robot more often fails to complete the move between them using the shared IK-based planner. In the new layout, for example, RTGR flips the LEGO brick in four of five trials, compared with one of five for Grasp + endpoint. This suggests that keeping intermediate poses helps the robot reuse a taught motion when the layout changes.

\begin{table}[!ht]
\centering\small
\setlength{\tabcolsep}{2pt}
\caption{\textbf{Task success with and without intermediate poses.} Both variants use the same planner. RTGR succeeds more often on all three tasks in both layouts, suggesting that preserving how the robot moves between grasp and endpoint helps it reuse the taught motion when the layout changes. Each cell reports five trials. RTGR results are from main Table~2.}
\label{tab:ablation}
\begin{tabular*}{\columnwidth}{@{\extracolsep{\fill}}clccc@{}}
\toprule
\multirow{2}{*}{Task} & \multirow{2}{*}{Method} &
\multirow{2}{*}{Demo inputs} & \multicolumn{2}{c}{Success rate (\%) by layout} \\
\cmidrule(l){4-5}
 & & & \footnotesize Same (A) & \footnotesize New (C) \\
\midrule
\multirow[c]{2}{*}{T1} & Grasp + endpoint & $T_g, T_e$ & 60\% & 60\% \\
 & \textbf{RTGR (ours)} & $T_g, M_D, T_e$ & \textbf{100\%} & \textbf{100\%} \\
\midrule
\multirow[c]{2}{*}{T2} & Grasp + endpoint & $T_g, T_e$ & 60\% & 40\% \\
 & \textbf{RTGR (ours)} & $T_g, M_D, T_e$ & \textbf{80\%} & \textbf{80\%} \\
\midrule
\multirow[c]{2}{*}{T3} & Grasp + endpoint & $T_g, T_e$ & 40\% & 20\% \\
 & \textbf{RTGR (ours)} & $T_g, M_D, T_e$ & \textbf{80\%} & \textbf{80\%} \\
\bottomrule
\end{tabular*}
\end{table}

\subsection{How many TCP poses does RTGR keep?}
\label{sec:retained-poses}
RTGR starts with the grasp reference $T_g$ and the manipulation endpoint $T_e$. It first splits segments that accumulate about half a turn or more. If interpolation within a segment exceeds either the position or orientation tolerance, RTGR adds the recorded TCP pose with the largest normalized interpolation error and checks the resulting segments. The retained $K+1$ poses (Table~\ref{tab:retained-poses}), expressed relative to $T_g$ in time order, form the demonstrated relative motion $M_D$ in main Eq.~(1).

\begin{table}[!ht]
\centering\small
\caption{\textbf{Pose counts for the demonstrated manipulation segment.} For each skill in main Fig.~8, we report the number of TCP poses recorded during teaching and the $K+1$ poses kept in the skill. With the same selection rule, RTGR keeps six poses for each drawer motion and 24 for LEGO flipping.}
\label{tab:retained-poses}
\begin{tabular*}{\columnwidth}{@{\extracolsep{\fill}}lcc@{}}
\toprule
\multirow{2}{*}{Task} & \multicolumn{2}{c}{Number of TCP poses} \\
\cmidrule(l){2-3}
 & Recorded & Kept ($K+1$) \\
\midrule
T1 Upper drawer opening & 383 & 6 \\
T2 Lower drawer opening & 466 & 6 \\
T3 LEGO flipping & 824 & 24 \\
\bottomrule
\end{tabular*}
\end{table}

\subsection{How often does ASPIRE encounter refusals before stopping?}
\label{sec:aspire-collision-refusals}
ASPIRE follows its published recovery instructions (main Ref.~[24]) without a fixed refusal threshold. Table~\ref{tab:aspire-collision-refusals} summarizes episodes in which the agent tries multiple motion plans before reporting that it cannot complete the task. Across T1--T3, ASPIRE averages 6.9 refusals per selected episode, and RTGR allows $n=10$ refusals for the same goal before requesting teaching for a motion it still cannot plan (Sec.~\ref{sec:request}).

\begin{table}[!ht]
\centering\small
\caption{\textbf{ASPIRE planning refusals.} We average over the five episodes with the most refusals per task family. Each distinct refused motion plan counts once.}
\label{tab:aspire-collision-refusals}
\begin{tabular*}{\columnwidth}{@{\extracolsep{\fill}}lc@{}}
\toprule
Task family & Mean planning refusals per episode \\
\midrule
T1 & 2.4 \\
T2 & 4.4 \\
T3 & 14.0 \\
\bottomrule
\end{tabular*}
\end{table}

\section{Implementation details}
\label{sec:implementation}
\subsection{How is the motion applied at the reached grasp?}
\label{sec:ground}
\begin{figure*}[!tp]
\centering
\includegraphics[width=\textwidth]{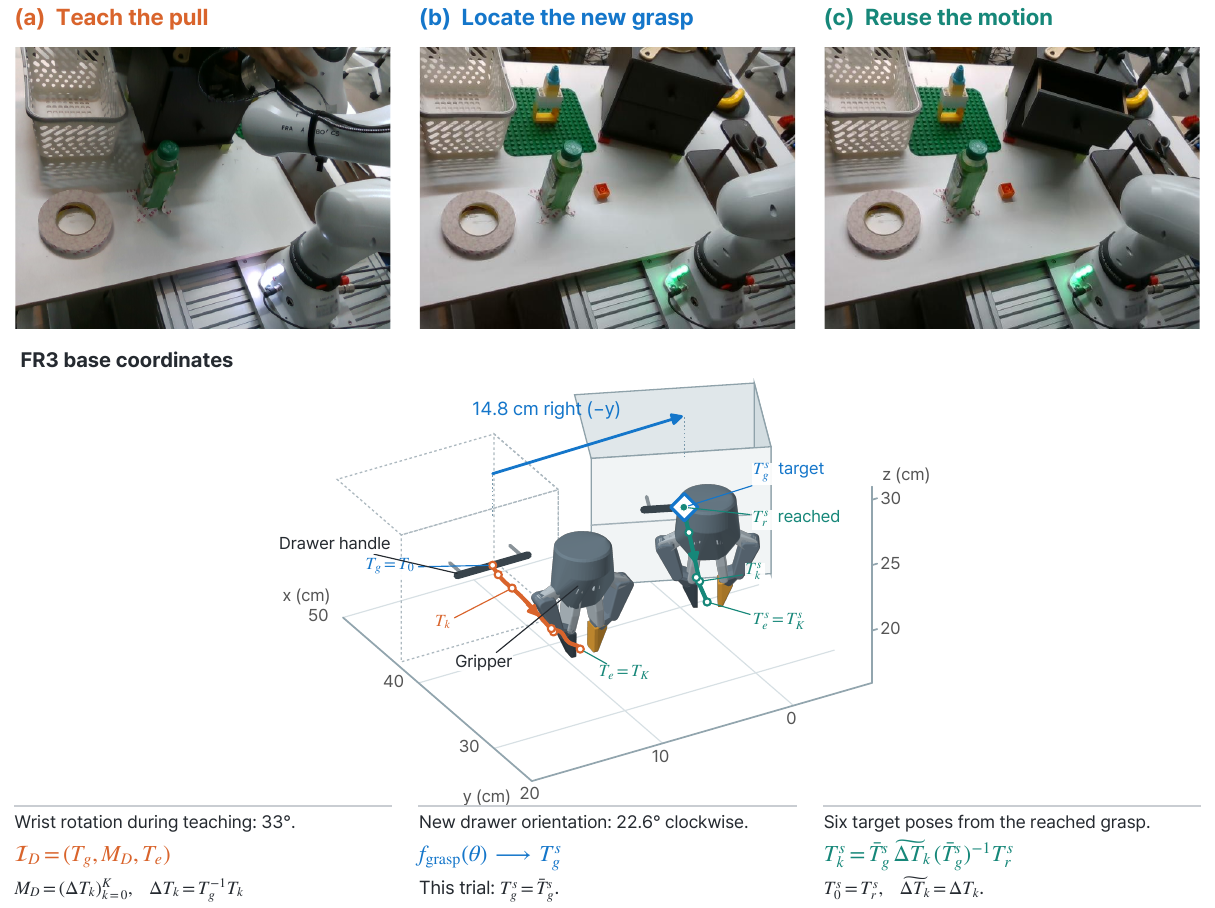}
\caption{\textbf{Reusing a taught upper-drawer pull in a rotated layout (T1).}
Both pulls share the FR3 base frame. Dark bars mark the drawer handles. The Robotiq gripper CAD is anchored at each endpoint and drawn at half scale to keep the pull paths visible.
(a) Orange traces the demonstration, with dots at the six stored poses.
(b) The handle moves 14.8~cm to the robot's right ($-y$), and the drawer rotates $22.6^\circ$ clockwise as viewed from above. In this trial, the target $T_g^s$ (blue diamond) equals the reference $\bar T_g^s$.
(c) The teal dot marks $T_r^s$, measured after closure, about 0.4~mm from the target position. From this pose the same skill generates the teal path using the stored $\mathcal I_D$.}
\label{fig:grasp-correction}
\end{figure*}

The agent selects the target grasp $T_g^s$ from current observations (main Sec.~3.3). Figure~\ref{fig:grasp-correction} illustrates the computation in main Fig.~8 using a different T1 demonstration from the one used for main Table~2. The observed handle locates the reference grasp $\bar T_g^s$, and scene alignment sets its orientation. The agent uses this reference as the default target and can adjust the target if planning fails. After closure, the robot measures the reached grasp $T_r^s$.

\paragraph{Carrying the grasp offset through the pull.}
At each stored pose $k$, the skill first places the taught motion at the new handle. It then applies the offset measured at closure, assuming the gripper maintains the same contact throughout the pull. This gives the target computed in lines~21--23 of main Fig.~8:
\begin{equation}
T_k^s =
\underbrace{\bigl(\bar T_g^s\,\widetilde{\Delta T}_k\bigr)}_{\text{reference path at pose }k}
\underbrace{\bigl((\bar T_g^s)^{-1}T_r^s\bigr)}_{\text{fixed grasp offset}} .
\label{eq:reached}
\end{equation}
At $k=0$ the target is exactly $T_r^s$. During a straight pull, the target moves along the reference pull direction even if the wrist closes at a different angle. During a turn, a gripper displaced from the reference axis follows an arc about that axis. If the reached and reference grasps coincide, the offset is the identity and Eq.~\eqref{eq:reached} reduces to main Eq.~(2).

In Fig.~\ref{fig:grasp-correction}, the reached grasp differs from the reference by 0.4~mm and $0.05^\circ$, so the grasp offset in Eq.~\eqref{eq:reached} is close to the identity. Both motion scales are one, and the skill applies all six stored poses in the rotated layout.

\subsection{How do Raw data and ENCORE use teaching?}
\label{sec:demo-baselines}
Raw data and ENCORE each build their own skill library from a kinesthetic recording of the task.\par\smallskip\noindent\textbf{Raw data.} The agent can inspect the full time-stamped recording from the fixed and wrist RGB-D cameras, along with TCP poses, joint states and gripper commands. The agent chooses which measurements to use and writes skill code through the standard ASPIRE interface. During frozen evaluation, a fresh agent reads the saved skills.

\noindent\textbf{ENCORE.} Our FR3 adaptation of ENCORE (main Ref.~[15]) selects keyframes at changes in the direction of end-effector travel or in the gripper command. The agent receives these keyframes, images from both cameras, and the sampled TCP trajectory. The agent writes a callable Python program, tests it through the robot interface and can revise it using execution feedback. During frozen evaluation, the saved program is executed as written and sets its motion targets from current observations.

\subsection{What happens before RTGR requests teaching?}
\label{sec:request}
\begin{figure*}[!tp]
\centering
\includegraphics[page=1,width=\textwidth]{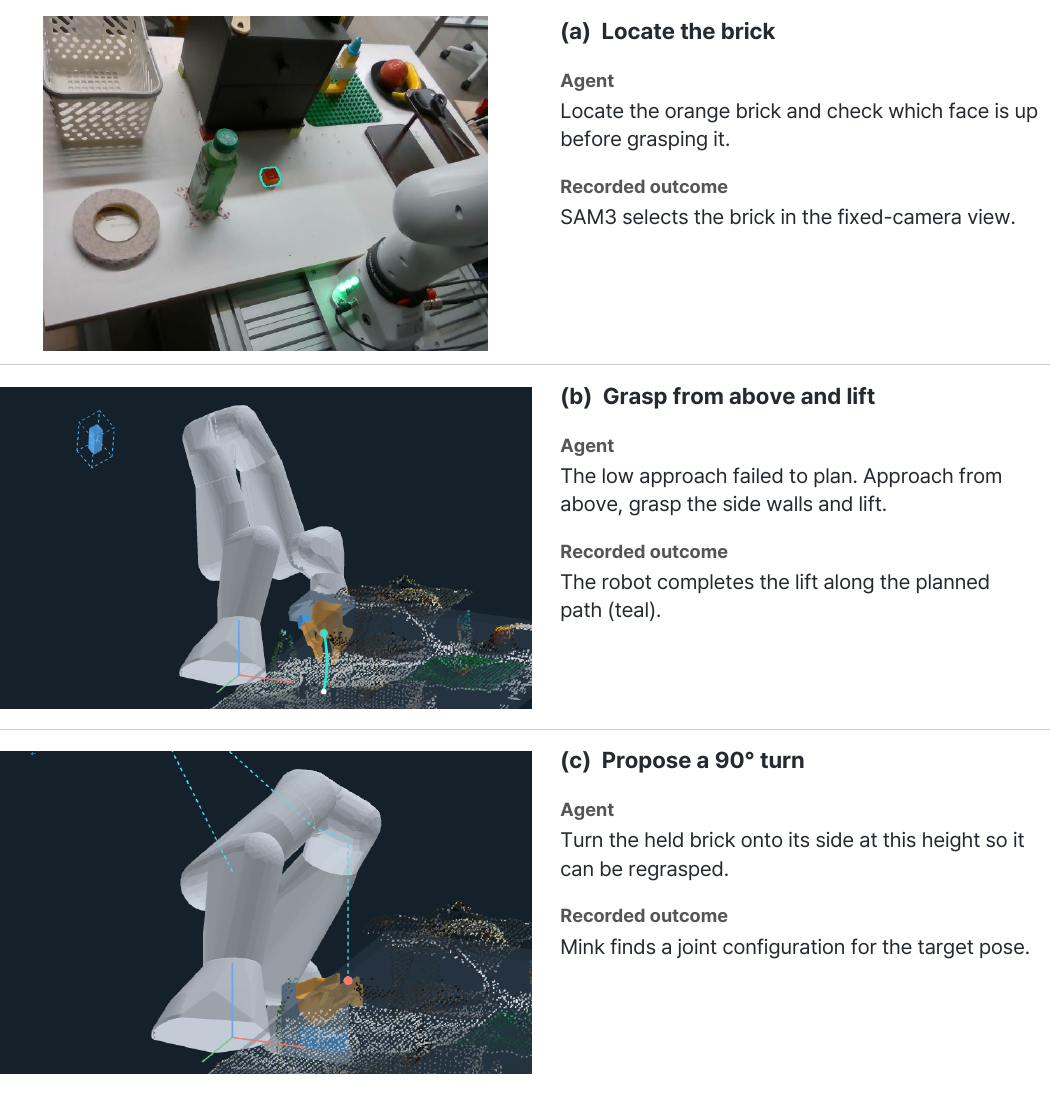}
\captionsetup{hypcap=false}\caption{\textbf{From a top-down grasp to a teaching request in one LEGO trial.} The robot lifts the brick, then proposes a turn that Mink can solve but cuRobo refuses before execution. Each panel pairs a selected planning decision with the corresponding camera or 3D view. The right column summarizes the agent's recorded messages.}
\label{fig:collision-checks}
\end{figure*}

Figure~\ref{fig:collision-checks} shows selected steps of one LEGO trial that ends in a teaching request (main Sec.~3.2). The agent locates the brick (a), grasps it from above and lifts it (b), and proposes a turn so that the brick can be regrasped (c). The turn is refused before execution, and a retry at a higher position with a different wrist orientation is refused because scene points lie inside the wrist and mount (d). After further proposals also fail, the agent keeps holding the brick and requests a demonstration of the turn (e).

\section{Evaluation details}
\label{sec:evaluation}
\subsection{Task-specific success criteria}
\label{sec:criteria}
All methods in main Tables~2--4 use the same physical success criteria. A successful trial requires a success report and operator confirmation of the final object state, including after autonomous corrections. In main Table~2, A and C use the acquisition object, and B and D use a new object.
\begin{itemize}\setlength\itemsep{0pt}
\item \textbf{Upper drawer opening (T1).} In A and C, the operator compares the drawer front with the cabinet before and after the pull to judge whether the drawer reaches the 10~cm opening target. In B and D, the red Jenga block is pulled out of the stack.
\item \textbf{Lower drawer opening (T2).} In A and C, the operator compares the drawer front with the cabinet before and after the pull to judge whether the drawer reaches the 5~cm opening target. In B and D, the blue Jenga block is pulled out of the stack.
\item \textbf{LEGO flipping (T3).} After release and retreat, the brick rests with its studs up (A, C), or the tin can stands upright with its top up (B, D).
\end{itemize}

\section{Additional qualitative samples}
\label{sec:qualitative}
\subsection{Which tasks succeed without teaching?}
\label{sec:basic-success}
Figure~\ref{fig:basic-success} checks that the adapted ASPIRE baseline can execute routine motions on our FR3 setup. Without teaching, it places an apple and a tape roll in a basket and unscrews a bottle cap.

\subsection{What does a taught skill store, and can it adapt?}
\label{sec:rotated-layout}
Figure~\ref{fig:stored-examples} pairs the wrist turn in the upper drawer pull, the side grasp in the lower drawer pull, and the lift and turn in LEGO flipping with camera frames from teaching. In an additional T1 trial, RTGR reuses the skill from the separate demonstration in Fig.~\ref{fig:grasp-correction}. It locates the handle after the cabinet is translated and rotated, then opens the drawer without further teaching (Fig.~\ref{fig:rotated-upper-drawer}). This illustrates that RTGR's demonstration-to-code conversion adapts the taught motion to a changed scene.

\subsection{When can a taught skill still fail?}
\label{sec:contact-failures}
RTGR does not reach 100\% in every condition of main Table~2. In practice, the object can slip in the gripper during execution, and RGB-D noise can shift the estimated contact so that the motion is blocked. Some motions are also difficult to teach from poses alone. In LEGO assembly, a person guides the robot to align and press the yellow brick. On its autonomous retry, the robot lifts, reseats and releases it (Fig.~\ref{fig:contact-failure-stills}). The bricks appear stacked, but engagement cannot be confirmed and the operator scores the trial as unsuccessful. Fingertip sensing could help distinguish a secure connection from placement.

\section{Instructions for the text-guidance baseline}
\label{sec:text}
For each task in main Table~4, Claude Code with Fable~5.2 (low reasoning effort) produces one instruction from three failed ASPIRE episodes. Its inputs are the robot states, tool results, and fixed and wrist camera views. It has no access to the kinesthetic recordings. Tables~\ref{tab:prompt-t1}--\ref{tab:prompt-t3} give the full instructions used for layouts A and C, in which the skill library is frozen.

\clearpage

\begin{figure*}[!tp]
\centering
\includegraphics[page=2,width=\linewidth]{supp-assets/figures/collision-checks-fig.pdf}
\captionsetup{skip=3pt}\caption*{\textbf{Figure~\ref{fig:collision-checks} (continued).} (d) The full robot view locates the refused goal. Panel (d, detail) shows the scene points inside the wrist and mount. (e) The agent requests teaching while the robot still holds the brick.}
\end{figure*}

\begin{figure*}[!tp]
\centering
\includegraphics[width=\linewidth]{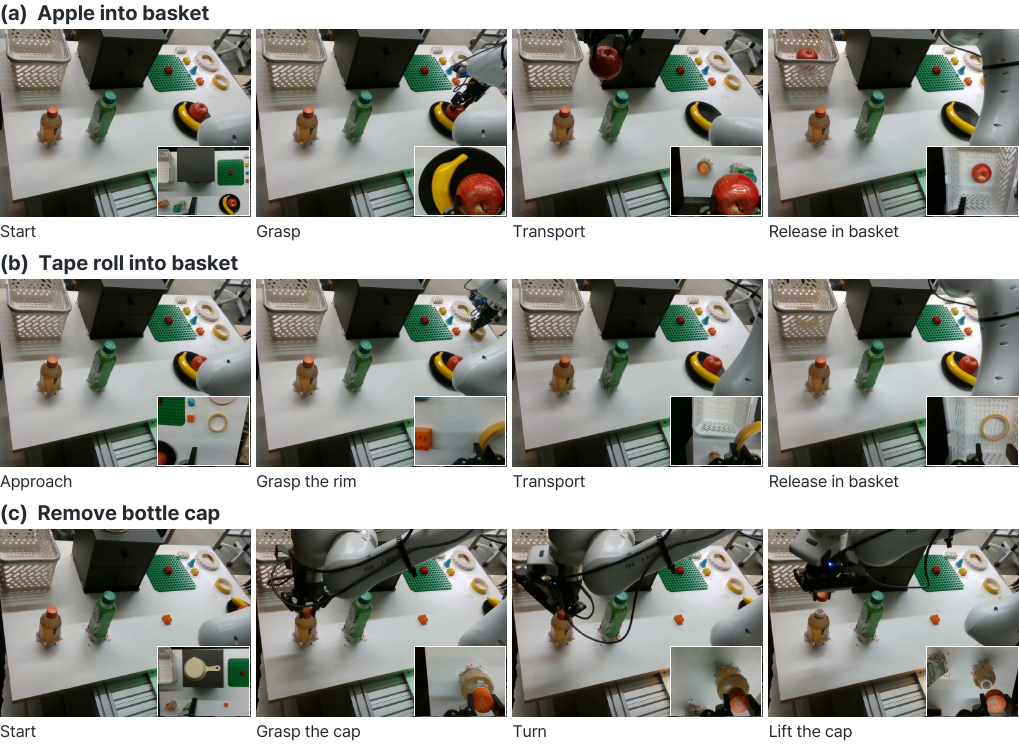}
\captionsetup{hypcap=false,skip=3pt}\caption{\textbf{Basic tasks completed without teaching.} Each row follows one trial from left to right. The fixed camera shows the workspace, and the lower-right inset shows the wrist view at the same point in the trial.}
\label{fig:basic-success}
\end{figure*}

\begin{figure*}[!tp]
\centering
\includegraphics[page=1,width=\linewidth]{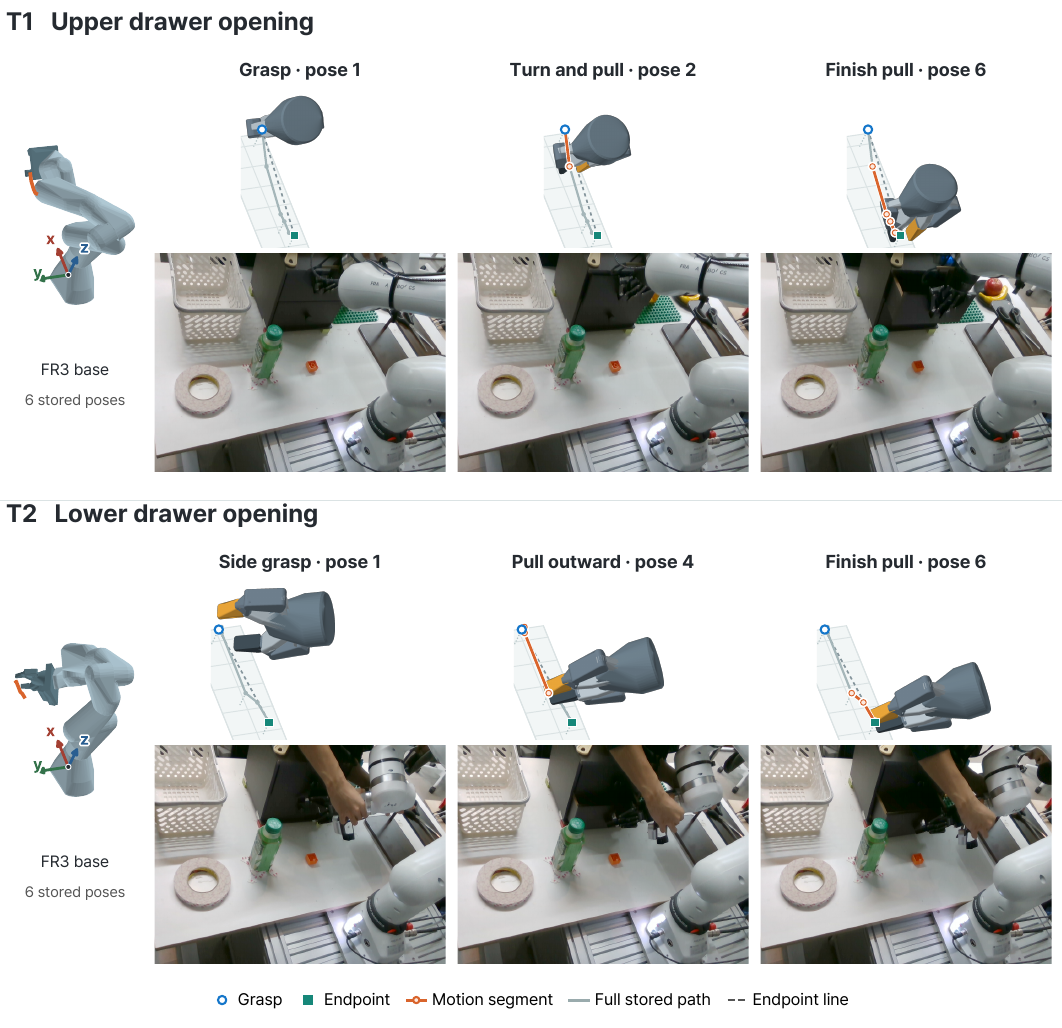}
\captionsetup{hypcap=false,skip=3pt}\caption{\textbf{Motions stored in the three frozen skills.} The two drawer pulls are shown from grasp to endpoint. Pose 1 denotes the grasp ($k=0$ in main Eq.~(1)). The blue circle marks the grasp, the orange segment shows the movement up to the pictured pose, and the teal square marks the endpoint. Gray connects all stored poses in the FR3 base frame. The half-scale gripper CAD shows the recorded orientation at each marked pose. Gold identifies the same finger pad throughout.}
\label{fig:stored-examples}
\end{figure*}

\begin{figure*}[!tp]
\centering
\includegraphics[page=2,width=\linewidth]{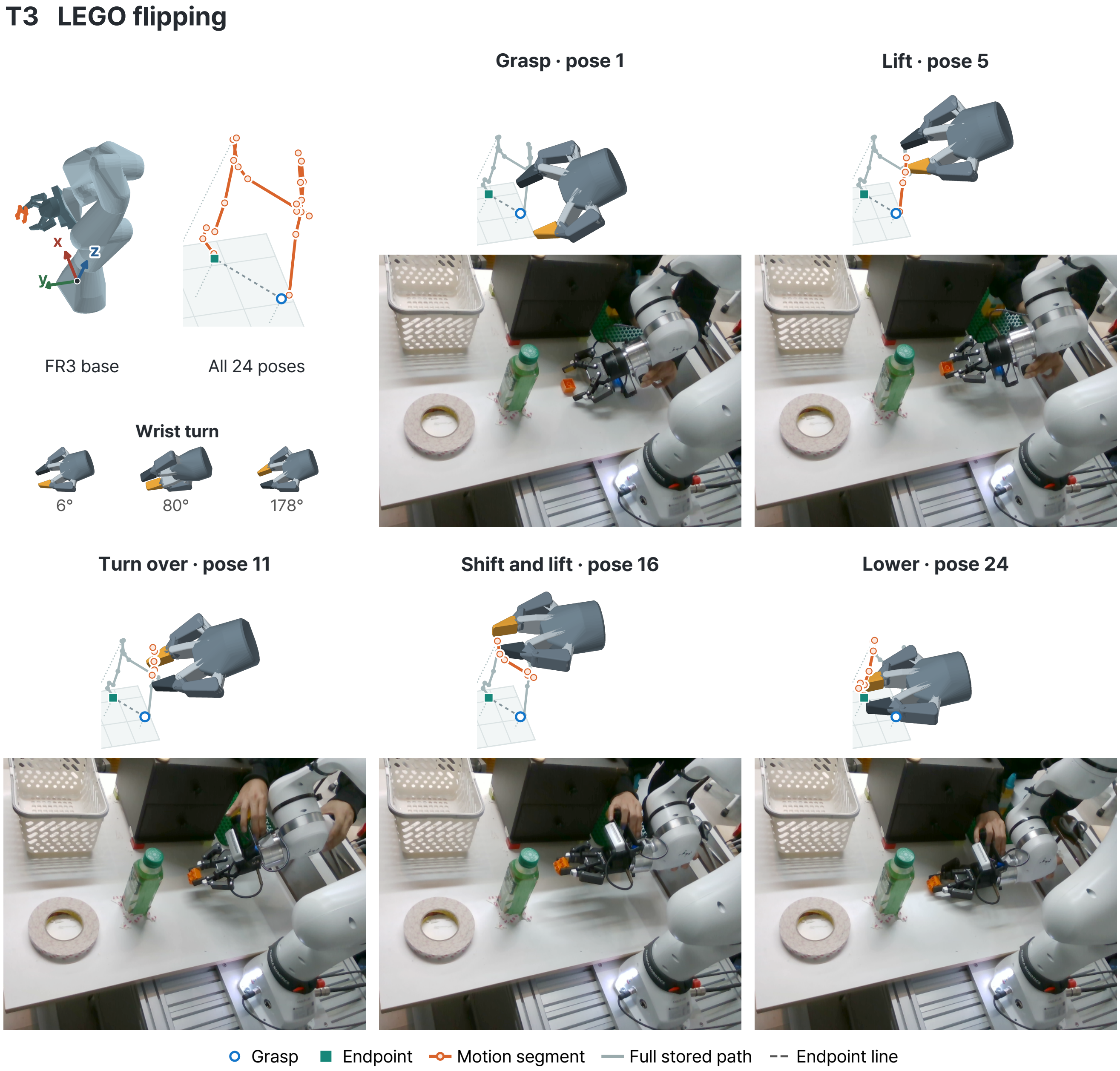}
\captionsetup{skip=3pt}\caption*{\textbf{Figure~\ref{fig:stored-examples} (continued).} T3 turns the brick over. Five frames show the grasp, lift, wrist turn, shift and descent. The overview connects all 24 stored poses. The intermediate poses show where the wrist turns and the brick shifts before descent.}
\end{figure*}

\begin{figure*}[!tp]
\centering
\includegraphics[width=\linewidth]{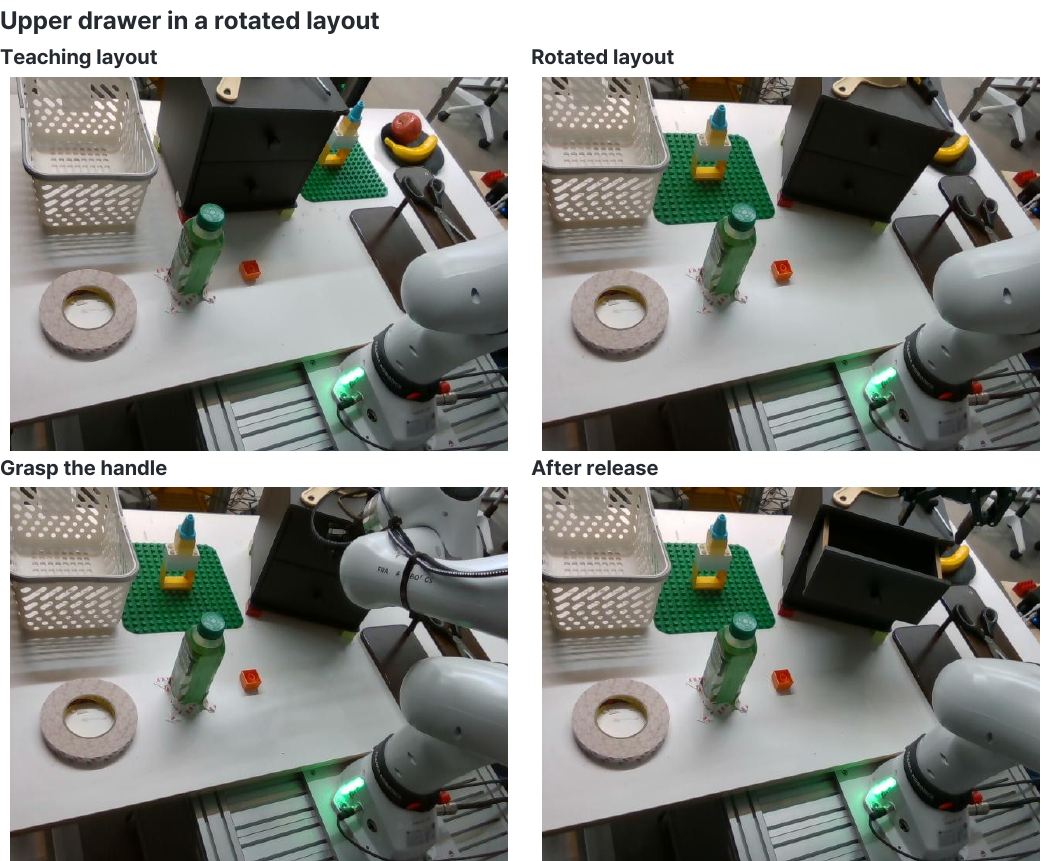}
\captionsetup{hypcap=false,skip=3pt}\caption{\textbf{Upper-drawer opening in a rotated layout (T1).} The top-left frame shows the teaching scene from Fig.~\ref{fig:grasp-correction}. The other three frames follow one reuse trial from the same fixed camera. After release, the handle is about 10~cm farther along the drawer's outward direction, as measured in RGB-D.}
\label{fig:rotated-upper-drawer}
\end{figure*}

\begin{figure*}[!tp]
\centering
\includegraphics[width=\linewidth]{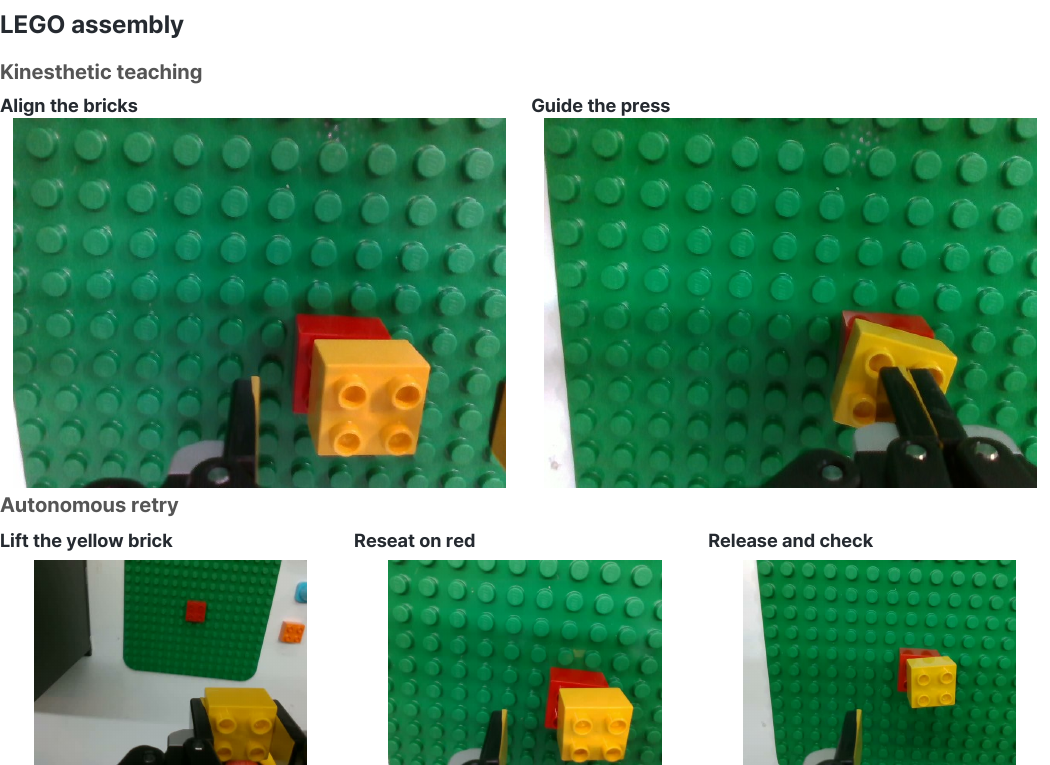}
\captionsetup{hypcap=false,skip=3pt}\caption{\textbf{Teaching and retrying LEGO assembly.} The two teaching frames show alignment and pressing. The three retry frames show lifting, reseating and release. The final view shows why appearance alone makes engagement difficult to verify.}
\label{fig:contact-failure-stills}
\end{figure*}

\upperdrawerprompt
\lowerdrawerprompt
\legoflipprompt